\documentclass[letterpaper]{article}
\usepackage{aaai2027}
\makeatletter
\gdef\copyright@text{Accepted at the AAAI-27 Workshop on Foundation Models and Generative AI for Finance (FinFM), Montr\'eal, February 2027.}
\makeatother
\usepackage[hyphens]{url}
\usepackage{graphicx}
\usepackage{natbib}
\usepackage{caption}
\usepackage{booktabs}
\usepackage{array}
\usepackage{amsmath}
\usepackage{amsfonts}
\usepackage{amssymb}
\usepackage{multirow}
\usepackage{subcaption}
\usepackage[all]{foreign}
\usepackage{adjustbox}
\usepackage{tikz}
\usetikzlibrary{shapes.geometric, arrows.meta, positioning, fit, backgrounds, calc}
\newif\ifhgoverview  \hgoverviewtrue
\newif\ifhgobjective \hgobjectivetrue

\definecolor{hgR}{RGB}{214,96,77}
\definecolor{hgB}{RGB}{67,147,195}
\definecolor{hgG}{RGB}{90,170,100}
\definecolor{hgY}{RGB}{236,190,70}
\definecolor{hgS0}{RGB}{30,140,140}
\definecolor{hgS1}{RGB}{50,100,170}
\definecolor{hgS2}{RGB}{205,115,35}
\definecolor{hgS3}{RGB}{160,115,20}
\definecolor{hgOb}{RGB}{112,80,165}

\def\hgtok#1#2#3#4#5{\node[tok,fill=#3,minimum width=#4cm] at ({#1},{#2}) {#5};}
\def\hgsq#1#2#3#4#5{\draw[fill=#3,draw=black!55,line width=0.3pt] ({#1},{#2}) rectangle ++({#4},{-#5});}
\def\hgsqd#1#2#3#4#5{\draw[fill=#3,draw=black!60,dashed,line width=0.4pt] ({#1},{#2}) rectangle ++({#4},{-#5});}
\def\hgmaskC#1#2#3{\foreach \mi in {0,...,4}{\foreach \mj in {0,...,4}{%
  \ifnum\mj>\mi \def\hgfill{white}\else\def\hgfill{#3!75}\fi
  \draw[fill=\hgfill,draw=black!35,line width=0.2pt] ({#1+\mj*0.13},{#2-\mi*0.13}) rectangle ++(0.13,-0.13);}}}
\def\hgmaskF#1#2#3{\foreach \mi in {0,...,4}{\foreach \mj in {0,...,4}{%
  \draw[fill=#3!75,draw=black!35,line width=0.2pt] ({#1+\mj*0.13},{#2-\mi*0.13}) rectangle ++(0.13,-0.13);}}}
\usepackage[capitalise]{cleveref}

\newcommand{\contractnote}{\ifx\thanks\relax\else\thanks{Work done under contract with Visa Inc.}\fi}

\title{HAT-GPT-S: A Structurally-Aware Foundation Model for Hierarchical Transaction Sequences}
\author{
    \normalfont\normalsize%
    \newcolumntype{A}{>{\centering\arraybackslash}p{1.68in}}%
    \begin{tabular}{@{}A@{\hspace{0.15em}}A@{\hspace{0.15em}}A@{\hspace{0.15em}}A@{}}
      {\large Jacek Haneczok} &
      {\large Simone Vettorel}\contractnote &
      {\large Katarzyna Baraniak} &
      {\large Szymon Hryniewski}\\
      Applied AI, Visa Inc. & Applied AI, Visa Inc. &
      Applied AI, Visa Inc. & Applied AI, Visa Inc.\\
      jhaneczo@visa.com & svettore@visa.com &
      kbarania@visa.com & shryniew@visa.com\\[0.9em]
      {\large Ilia Kotelnikov} &
      {\large Alvaro Paez Ramirez} &
      {\large Karol Pysiak} &
      {\large Chiranjeet Chetia}\\
      Applied AI, Visa Inc. & Applied AI, Visa Inc. &
      Applied AI, Visa Inc. & Applied AI, Visa Inc.\\
      ikotelni@visa.com & alvramir@visa.com &
      kpysiak@visa.com & cchetia@visa.com
    \end{tabular}%
}
\affiliations{
}

\begin{document}
\maketitle

\begin{abstract}
We introduce HAT-GPT-S, a foundation model for hierarchically structured
sequences, demonstrated on payment transaction data: histories with inherent
structure across multiple levels, yet typically modeled as flat
sequences. HAT-GPT-S composes Transformers hierarchically along the
levels of data organization: a causal encoder learns temporal patterns locally within
transactions grouped by categorical attributes, and a bidirectional encoder
aggregates them into higher-level, entity-wide representations. Amounts are modeled numerically
rather than discretized, preserving additivity across hierarchy levels, and a
quantile objective at the group and aggregate levels trains the group forecasts
toward one consistent scenario per quantile level, rather than leaving
consistency to post-hoc reconciliation. We evaluate five
real-world downstream tasks in two regimes: cashflow forecasting,
spending-activity prediction, and trend detection are read by direct inference from the
model's predictions; churn and fraud are assessed through the learned
embeddings. Against classical (XGBoost), tabular-foundation (TabDPT), and
relational-foundation (KumoRFM-2) baselines,
the model matches the strongest baseline at the group level and exceeds all
baselines at the entity level, while learning reusable representations that
support broad downstream adaptation.
\end{abstract}

\section{Introduction}
\label{sec:intro}
Foundation models have reshaped language, vision, and multimodal AI, largely
through the Transformer and self-attention
\cite{bommasani2021opportunities,vaswani2017attention,devlin2019bert,brown2020language}.
Progress has been slower for tabular data \cite{van2024tabular} and for irregular event sequences, and slower still for financial foundation models trained on payment transactions, where privacy constraints and proprietary ownership impede large-scale pretraining \cite{liu2025multimodal}. The
data is also intrinsically hard: transactions mix numerical amounts, categorical
identifiers, and temporal signals, arrive as irregularly timed events rather than
regularly sampled series \cite{padhi2021tabular}, are sparse over a large space of
possible transactions, and carry dependencies across accounts, merchants, and
geographies at multiple timescales. Payments therefore
admit no obvious representation, pretraining objective, or scaling recipe.

These difficulties are not purely representational. In practice the same forecasts are consumed at several levels at once: a card's spend at one merchant for relationship and settlement
planning, its spend within a category for budgeting and risk scoring, and its
total for credit limits and cash-flow forecasting. If the granular predictions do not form one consistent picture of the entity, each
downstream use gets a different answer and the mismatch has to be reconciled
afterwards. Training the forecasts toward one consistent picture replaces that step.

We introduce HAT-GPT-S (Hierarchical Attention Transformer--GPT with Structural
Inductive Bias), a foundation model whose inductive bias mirrors the
hierarchical organization of sequences, demonstrated on payment transaction
data: GPT-style causal encoders are pretrained autoregressively within each
group, a hierarchical attention stage combines them into an entity-wide
representation, and the structural inductive bias is the grouping itself. The
target is money flow at the level it is consumed: a month of spend for a whole
card, decomposed across its transaction groups and equal to their sum; the
formulation is not tied to this granularity (\Cref{tab:scope}).
\Cref{fig:architecture} shows the architecture, and
\Cref{tab:levels-to-architecture} maps each stage to the structural assumption
it encodes and the loss that supervises it. Our contributions are:

\begin{figure*}[t]
\centering
\ifhgoverview\def\hgyTwo{-2.8}\else\def\hgyTwo{0}\fi
\ifhgoverview\def\hgyThree{-9.7}\else\def\hgyThree{-6.9}\fi
\begin{adjustbox}{max width=\textwidth}
\begin{tikzpicture}[
  x=1cm, y=1cm,
  every node/.style={font=\scriptsize, inner sep=1.5pt},
  panel/.style={rounded corners=5pt, line width=0.8pt, draw=#1, fill=#1!7},
  blk/.style={rounded corners=4pt, line width=0.9pt, draw=#1, fill=#1!16},
  badge/.style={circle, fill=#1, text=white, font=\footnotesize\bfseries, inner sep=0pt, minimum size=0.46cm},
  ttl/.style={font=\footnotesize\bfseries, anchor=west},
  note/.style={font=\scriptsize, text=black!70, align=center},
  tok/.style={draw=black!65, line width=0.4pt, minimum height=0.55cm, inner sep=0pt, font=\scriptsize, align=center},
  op/.style={rounded corners=3pt, draw=black!60, fill=yellow!16, line width=0.5pt, align=center, font=\scriptsize},
  arr/.style={-{Stealth[length=4pt,width=3.4pt]}, line width=0.8pt, black!70},
]

\ifhgoverview
\draw[rounded corners=6pt, draw=black!40, fill=black!3, line width=0.7pt] (0,0) rectangle (17.6,-2.5);
\node[fill=black!78, text=white, rounded corners=5pt, font=\footnotesize\bfseries, inner xsep=7pt, inner ysep=3pt] at (1.3,0) {HAT-GPT-S};
\foreach \xz/\cz/\nz/\nm in {0.25/hgS0/0/{Grouping by $G$}, 3.65/hgS1/1/{Within-group}, 7.05/hgS2/2/{Cross-group}, 10.45/hgS3/3/{Entity-level}}{%
  \draw[panel=\cz] (\xz,-0.5) rectangle ({\xz+3.1},-2.35);
  \node[badge=\cz] at ({\xz+0.25},-0.78) {\nz};
  \node[ttl, font=\scriptsize\bfseries] at ({\xz+0.52},-0.78) {\nm};}

\foreach \c [count=\i from 0] in {hgR,hgB,hgG,hgR,hgB,hgG}{\hgsq{0.5+0.2*\i}{-1.05}{\c!65}{0.18}{0.4}}
\draw[arr] (1.78,-1.25) -- (2.15,-1.25);
\foreach \y/\c in {-0.98/hgR,-1.2/hgB,-1.42/hgG}{%
  \foreach \x in {2.3,2.5,2.7}{\hgsq{\x}{\y}{\c!65}{0.17}{0.18}}
  \hgsqd{2.95}{\y}{\c!25}{0.17}{0.18}}
\node[align=center] at (1.8,-1.95) {$\mathbf{y}_{1:n}\xrightarrow{G}\{\mathbf{s}_1,\ldots,\mathbf{s}_K\}$};

\foreach \i in {0,...,3}{\hgsq{3.95+0.25*\i}{-1.1}{hgB!50}{0.2}{0.38}}
\hgmaskC{5.5}{-1.0}{hgS1}
\node[align=center] at (5.2,-1.95) {$p(\bar{\mathbf{y}}_r^k\mid\bar{\mathbf{y}}_{1:r-1}^k,\,g_k)$};

\foreach \x/\c in {7.35/hgR, 7.6/hgB, 7.85/hgG}{\hgsq{\x}{-1.1}{\c!60}{0.2}{0.38}}
\hgmaskF{8.7}{-1.0}{hgS2}
\node[align=center] at (8.6,-1.95) {$\mathbf{h}=\mathrm{BiAttn}(\{\mathbf{e}_{\mathbf{s}_k}\}_k)$};

\hgsq{10.75}{-1.1}{hgY!70}{0.2}{0.38}
\draw[arr] (11.05,-1.29) -- (11.55,-1.29);
\hgsq{11.65}{-1.1}{hgY!70}{0.2}{0.38}
\node[align=center] at (12.0,-1.97) {$\mathbf{h}_{\mathrm{entity}}=$\\ $\mathrm{BiAttn}(\{\mathbf{e}_0,\mathbf{e}_{\mathbf{s}_1},\ldots\})_0$};

\draw[panel=gray] (13.85,-0.5) rectangle (17.35,-2.35);
\node[ttl, font=\scriptsize\bfseries] at (14.0,-0.78) {Outputs};
\node[note, anchor=west, align=left] at (14.0,-1.3) {$\hat{\mathbf{s}}^{q}$: group quantiles\\ $\mathbf{1}^{\top}\hat{\mathbf{s}}^{q}$: entity forecast};
\node[note, anchor=west, align=left] at (14.0,-1.95) {$\mathbf{h}_{\mathrm{entity}}$: entity embedding};

\foreach \xa/\xb in {3.35/3.65, 6.75/7.05, 10.15/10.45, 13.55/13.85}{\draw[arr] (\xa,-1.38) -- (\xb,-1.38);}

\fi

\begin{scope}[shift={(0,\hgyTwo)}]

\begin{scope}[shift={(0,0)}]
\draw[panel=hgS0] (0,0) rectangle (4.8,-6.6);
\node[badge=hgS0] at (0.38,-0.38) {0};
\node[ttl] at (0.72,-0.38) {Stage~0: data structuring};
\node[note] at (2.4,-0.92) {time-ordered transactions};
\foreach \c [count=\i from 0] in {hgR,hgB,hgG,hgR,hgB,hgR,hgG,hgB,hgG,hgR}{\hgsq{0.45+0.38*\i}{-1.1}{\c!65}{0.34}{0.45}}
\draw[arr, black!45] (0.45,-1.72) -- (4.2,-1.72);
\node[note] at (2.4,-1.97) {$\tau_1\le\tau_2\le\cdots\le\tau_n$};
\node[note, font=\scriptsize\itshape] at (2.4,-2.42) {different generating mechanisms;\\ ordering partially arbitrary};
\draw[arr] (2.4,-2.75) -- (2.4,-3.0);
\node[op, minimum width=4.2cm, minimum height=0.7cm] at (2.4,-3.35) {{\footnotesize\bfseries Group by $G$}\\ key $g_k$: categorical attributes};
\draw[arr] (2.4,-3.7) -- (2.4,-3.95);
\node[note] at (1.4,-4.08) {input};
\node[note] at (2.93,-4.08) {target};
\foreach \y/\c/\gn in {-4.25/hgR/1, -4.65/hgB/2, -5.25/hgG/K}{%
  \node[text=\c, font=\scriptsize\bfseries] at (0.4,{\y-0.15}) {$g_{\gn}$};
  \foreach \x in {0.75,1.05,1.35}{\hgsq{\x}{\y}{\c!65}{0.26}{0.3}}
  \node at (1.8,{\y-0.15}) {$\cdots$};
  \hgsq{2.0}{\y}{\c!65}{0.26}{0.3}
  \node at (2.5,{\y-0.15}) {$\to$};
  \hgsqd{2.8}{\y}{\c!25}{0.26}{0.3}}
\node at (1.4,-5.0) {$\vdots$};
\node at (2.93,-5.0) {$\vdots$};
\node[note, text width=4.4cm] at (2.4,-6.1) {elements: single transactions or\\ temporal aggregates (e.g., monthly $\Sigma$),\\ in input and target};
\end{scope}

\begin{scope}[shift={(5.1,0)}]
\draw[panel=hgS1] (0,0) rectangle (6.1,-6.6);
\node[badge=hgS1] at (0.38,-0.38) {1};
\node[ttl] at (0.72,-0.38) {Stage~1: sequence Transformer};
\node[note] at (3.05,-0.88) {each group $k$ on its own};
\hgtok{0.86}{-1.65}{orange!35}{0.62}{$g_k^{(1)}$}
\hgtok{1.55}{-1.65}{orange!35}{0.62}{$g_k^{(2)}$}
\node at (2.05,-1.65) {$\cdots$};
\hgtok{2.62}{-1.65}{orange!35}{0.95}{$g_k^{(n_{\mathrm{cat}})}$}
\hgtok{3.62}{-1.65}{hgB!45}{0.62}{$\bar{\mathbf{y}}^{k}_1$}
\hgtok{4.3}{-1.65}{hgB!45}{0.62}{$\bar{\mathbf{y}}^{k}_2$}
\node at (4.78,-1.65) {$\cdots$};
\hgtok{5.35}{-1.65}{hgB!45}{0.8}{$\bar{\mathbf{y}}^{k}_{n_k}$}
\draw[black!50, line width=0.4pt] (0.5,-2.0) -- (3.1,-2.0);
\draw[black!50, line width=0.4pt] (3.35,-2.0) -- (5.8,-2.0);
\node[note, text width=2.5cm] at (1.8,-2.4) {key tokens $g_k$:\\ separate embeddings};
\node[note, text width=2.4cm] at (4.6,-2.55) {$\bar{\mathbf{y}}^{k}_{r}$ tokens:\\ one joint embedding\\ per timestep};
\node[op, minimum width=1.5cm, minimum height=0.42cm] at (1.5,-3.05) {pos.\ encoding};
\draw[arr] (2.25,-3.05) -- (3.01,-3.05);
\node[draw, circle, fill=yellow!20, inner sep=0pt, minimum size=0.42cm, font=\footnotesize] at (3.22,-3.05) {$+$};
\draw[arr] (3.22,-2.0) -- (3.22,-2.84);
\draw[arr] (3.22,-3.26) -- (3.22,-3.55);
\draw[blk=hgS1] (0.5,-3.55) rectangle (5.8,-4.75);
\node[align=center] at (2.6,-4.15) {{\footnotesize\bfseries Transformer}\\ causal self-attention};
\hgmaskC{4.8}{-3.8}{hgS1}
\draw[arr] (2.6,-4.75) -- (2.6,-4.99);
\node[op, minimum width=2.6cm, minimum height=0.42cm] at (2.6,-5.2) {last position};
\draw[arr] (2.6,-5.41) -- (2.6,-5.6);
\hgtok{2.6}{-5.88}{hgB!60}{1.0}{$\mathbf{e}_{\mathbf{s}_k}$}
\node[note] at (2.6,-6.32) {subsequence embedding};
\end{scope}

\begin{scope}[shift={(11.5,0)}]
\draw[panel=hgS2] (0,0) rectangle (6.1,-6.6);
\node[badge=hgS2] at (0.38,-0.38) {2};
\node[badge=hgS3] at (0.88,-0.38) {3};
\node[ttl] at (1.25,-0.38) {Stage~2+3: set Transformer};
\hgtok{0.85}{-1.75}{hgY!70}{0.62}{$\mathbf{e}_0$}
\hgtok{1.65}{-1.75}{hgR!60}{0.62}{$\mathbf{e}_{\mathbf{s}_1}$}
\hgtok{2.4}{-1.75}{hgB!60}{0.62}{$\mathbf{e}_{\mathbf{s}_2}$}
\node at (2.95,-1.75) {$\cdots$};
\hgtok{3.5}{-1.75}{hgG!60}{0.62}{$\mathbf{e}_{\mathbf{s}_K}$}
\node[badge=hgS3, minimum size=0.36cm] at (0.5,-1.4) {3};
\node[badge=hgS2, minimum size=0.36cm] at (3.9,-1.4) {2};
\node[note, anchor=west, align=left] at (4.3,-1.75) {$\mathbf{e}_0$: learnable\\ token at\\ position 0};
\foreach \x in {0.85,1.65,2.4,3.5}{\draw[arr] (\x,-2.03) -- (\x,-2.98);}
\draw[blk=hgS2] (0.3,-3.0) rectangle (5.6,-4.2);
\node[align=center] at (2.5,-3.6) {{\footnotesize\bfseries Transformer}\\ bidirectional self-attention};
\hgmaskF{4.7}{-3.2}{hgS2}
\foreach \x in {0.95,2.55,3.25,4.3}{\draw[arr] (\x,-4.2) -- (\x,-4.58);}
\hgtok{0.95}{-4.85}{hgY!70}{0.95}{$\mathbf{h}_{\mathrm{entity}}$}
\hgtok{2.55}{-4.85}{hgR!60}{0.62}{}
\hgtok{3.25}{-4.85}{hgB!60}{0.62}{}
\node at (3.75,-4.85) {$\cdots$};
\hgtok{4.3}{-4.85}{hgG!60}{0.62}{}
\foreach \x in {0.95,2.55,3.25,4.3}{\draw[arr] (\x,-5.12) -- (\x,-5.3);}
\draw[blk=hgS3] (0.2,-5.3) rectangle (1.95,-6.35);
\node[align=center] at (1.075,-5.82) {linear head:\\ entity\\ statistics};
\draw[blk=hgS2] (2.3,-5.3) rectangle (5.8,-6.35);
\node[align=center] at (4.05,-5.82) {linear head:\\ group quantiles\\ $\hat{\mathbf{s}}^{q}\in\mathbb{R}^{K}$, $q\in Q$};
\node[badge=hgS3, minimum size=0.36cm] at (0.2,-5.3) {3};
\node[badge=hgS2, minimum size=0.36cm] at (2.3,-5.3) {2};
\end{scope}

\draw[arr, hgS0, line width=1.1pt] (4.8,-4.5) -- (4.95,-4.5) -- (4.95,-1.65) -- (5.55,-1.65);
\draw[arr, hgS1, line width=1.1pt] (8.25,-5.88) -- (11.35,-5.88) -- (11.35,-0.95) -- (13.9,-0.95) -- (13.9,-1.47);

\end{scope}

\ifhgobjective
\begin{scope}[shift={(0,\hgyThree)}]
\draw[panel=hgOb] (0,0) rectangle (17.6,-2.5);
\node[ttl] at (0.3,-0.33) {Read-out and objective};

\foreach \bx/\sA/\sB/\sC/\ql in {1.2/0.14/0.11/0.09/0.25, 2.6/0.24/0.20/0.17/0.5, 4.0/0.35/0.30/0.25/0.75}{%
  \fill[hgR!70] ({\bx-0.45},-2.0) rectangle ({\bx+0.45},{-2.0+\sA});
  \fill[hgB!70] ({\bx-0.45},{-2.0+\sA}) rectangle ({\bx+0.45},{-2.0+\sA+\sB});
  \fill[hgG!70] ({\bx-0.45},{-2.0+\sA+\sB}) rectangle ({\bx+0.45},{-2.0+\sA+\sB+\sC});
  \draw[black!60, line width=0.3pt] ({\bx-0.45},-2.0) rectangle ({\bx+0.45},{-2.0+\sA+\sB+\sC});
  \node[note] at (\bx,{-2.0+\sA+\sB+\sC+0.2}) {$\mathbf{1}^{\top}\hat{\mathbf{s}}^{q}$};
  \node[note] at (\bx,-2.2) {$q{=}\ql$};}

\foreach \ry/\clr/\nm/\lab/\lsym/\txt in {
  -0.2/hgS1/1/{per group}/{\mathcal{L}_{\mathrm{group}}}/{pinball loss per group;\\ max over $q\in Q$},
  -0.95/hgS2/2/{sum over groups}/{\mathcal{L}_{\mathrm{agg}}}/{pinball on $\mathbf{1}^{\top}\hat{\mathbf{s}}^{q}$ vs.\\ entity total; max over $q$},
  -1.7/hgS3/3/{entity statistics}/{\mathcal{L}_{\mathrm{entity}}}/{Huber loss on entity\\ statistics from $\mathbf{h}_{\mathrm{entity}}$}}{%
  \draw[rounded corners=3pt, draw=hgOb!45, fill=white, line width=0.5pt] (5.7,\ry) rectangle (12.7,{\ry-0.7});
  \draw[rounded corners=3pt, draw=none, fill=hgOb!70] (5.7,\ry) rectangle (8.2,{\ry-0.7});
  \node[badge=\clr, minimum size=0.4cm, draw=white, line width=0.6pt] at (5.45,{\ry-0.35}) {\nm};
  \node[text=white, font=\scriptsize\bfseries] at (6.95,{\ry-0.35}) {\lab};
  \node[font=\footnotesize] at (8.95,{\ry-0.35}) {$\lsym$};
  \node[note, anchor=west, align=left] at (9.55,{\ry-0.35}) {\txt};}

\draw[hgOb, line width=0.8pt] (12.7,-0.55) -- (12.9,-0.55) -- (12.9,-2.05) -- (12.7,-2.05);
\draw[hgOb, line width=0.8pt] (12.7,-1.3) -- (12.9,-1.3);
\draw[arr, hgOb] (12.9,-1.3) -- (13.3,-1.3);
\draw[blk=hgOb] (13.3,-0.2) rectangle (17.3,-2.4);
\node[align=center, font=\footnotesize] at (15.3,-1.3) {$\mathcal{L}_{\mathrm{total}}=\mathcal{L}_{\mathrm{group}}$\\ $+\,\lambda_{\mathrm{agg}}\mathcal{L}_{\mathrm{agg}}$\\ $+\,\lambda_{\mathrm{entity}}\mathcal{L}_{\mathrm{entity}}$};
\end{scope}
\fi

\end{tikzpicture}
\end{adjustbox}
\caption{HAT-GPT-S. The numbered circles 0--3 mark the four stages of \Cref{tab:levels-to-architecture}: (0) grouping by $G$, (1) within-group autoregressive, (2) cross-group conditional independence, (3) entity-level representation. The formula under each stage in the top strip is its operation in that table. Stage 0 splits a flat history into group subsequences. Stage 1 encodes each group with a causal sequence Transformer. Stages 2 and 3 are realized by one bidirectional set Transformer, at the group positions and at a learnable entity token. At the bottom, the group quantiles are read out as one scenario per quantile level, and Stages 1--3 are supervised by $\mathcal{L}_{\text{group}}$, $\mathcal{L}_{\text{agg}}$ and $\mathcal{L}_{\text{entity}}$. Color coding: red, blue, and green denote groups throughout and yellow the entity token of Stage~3; in Stage~1, shown for a single group, orange marks its grouping-key tokens and blue its time-ordered complement tokens; panel frames and numbered circles are colored by stage.}
\label{fig:architecture}
\end{figure*}
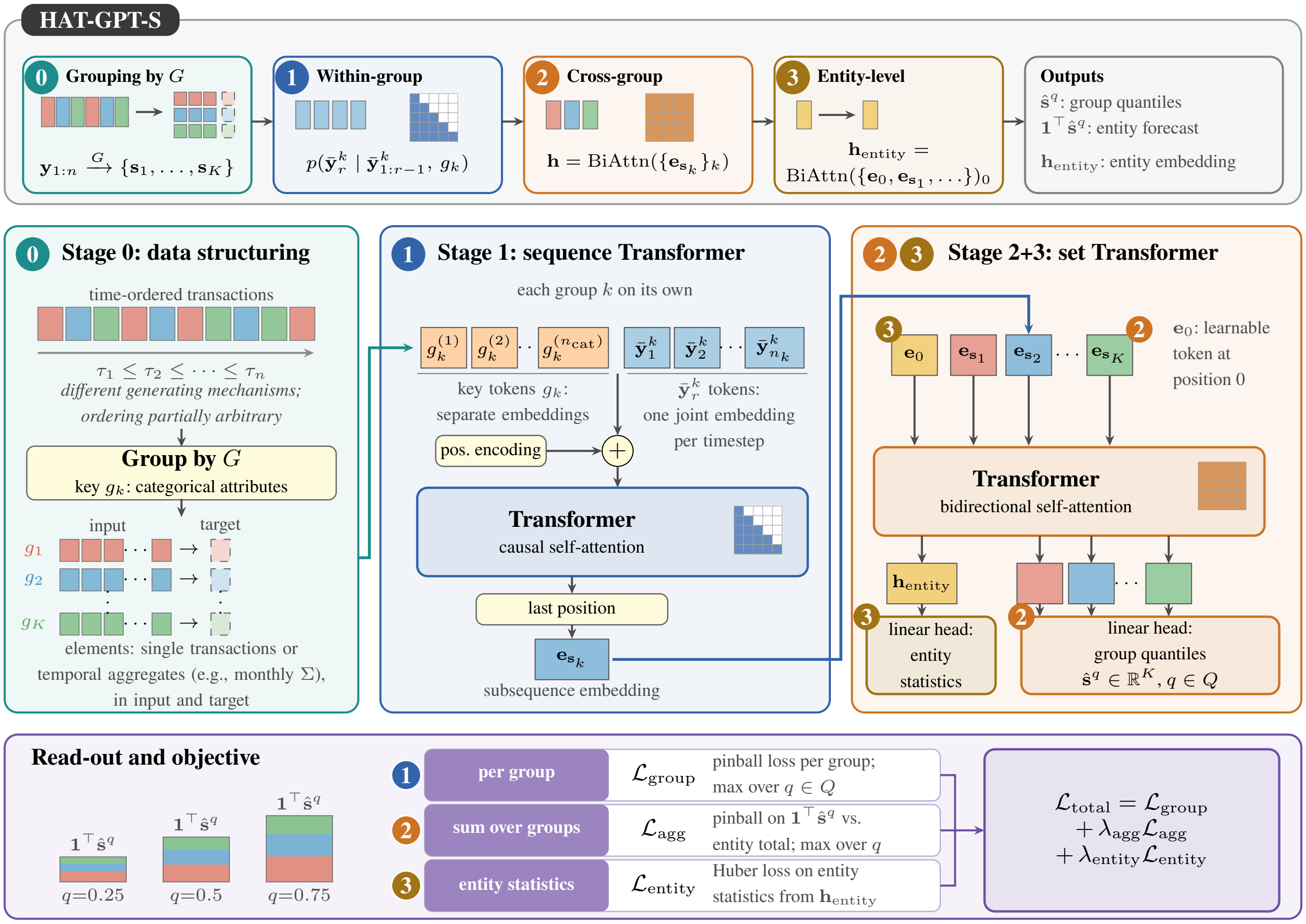

\begin{table*}[t]
\centering
\small\setlength{\tabcolsep}{4pt}
\begin{tabular}{@{}
  >{\raggedright\arraybackslash}m{2.4cm}
  >{\raggedright\arraybackslash}m{3.3cm}
  >{\raggedright\arraybackslash}m{3.7cm}
  >{\raggedright\arraybackslash}m{3.4cm}
  >{\raggedright\arraybackslash}m{1.5cm}
  >{\raggedright\arraybackslash}m{1.9cm}
@{}}
\toprule
\textbf{Stage} & \textbf{Structural assumption} & \textbf{Operation} & \textbf{Architecture} & \textbf{Attention} & \textbf{Supervision} \\
\midrule
\textbf{0}~~Grouping by $G$ (conditioning) &
  group key given; between-group interleaving order largely uninformative &
  $\mathbf{y}_{1:n} \xrightarrow{G} \{\mathbf{s}_1, \ldots, \mathbf{s}_K\}$ &
  data structuring\newline (Fig.~\ref{fig:architecture}, Stage~0) &
  -- & -- \\
\addlinespace
\textbf{1}~~Within-group autoregressive &
  next unit of group $k$ depends on its own history and key &
  $p(\bar{\mathbf{y}}_r^k \mid \bar{\mathbf{y}}_{1:r-1}^k,\, g_k)$ &
  sequence Transformer; last position $\to \mathbf{e}_{\mathbf{s}_k}$\newline (Fig.~\ref{fig:architecture}, Stage~1) &
  causal &
  $\mathcal{L}_{\text{group}}$\newline (per group) \\
\addlinespace
\textbf{2}~~Cross-group conditional independence &
  groups independent given a shared entity state $\mathbf{h}$; dependence carried by $\mathbf{h}$ &
  $\mathbf{h} = \mathrm{BiAttn}(\{\mathbf{e}_{\mathbf{s}_k}\}_k)$;\newline
  $p(\bar{\mathbf{y}}_{n_k+1}^k \mid \bar{\mathbf{y}}_{1:n_k}^k,\, g_k,\, \mathbf{h})$ &
  set Transformer; per-group output positions\newline (Fig.~\ref{fig:architecture}, Stage~2) &
  bidirectional &
  $\mathcal{L}_{\text{agg}}$\newline (sum over groups) \\
\addlinespace
\textbf{3}~~Entity-level representation &
  one dedicated entity summary; conditional-independence structure unchanged &
  $\mathbf{h}_{\text{entity}} = \mathrm{BiAttn}(\{\mathbf{e}_0, \mathbf{e}_{\mathbf{s}_1}, \ldots\})_0$ &
  same set Transformer; learnable token $\mathbf{e}_0$ at position~0\newline (Fig.~\ref{fig:architecture}, Stage~3) &
  bidirectional &
  $\mathcal{L}_{\text{entity}}$\newline (Huber on entity statistics) \\
\bottomrule
\end{tabular}
\caption{Correspondence between the stages of the hierarchical factorization
\eqref{eq:hier-fact-general}, the structural assumption each encodes, the
architecture that realizes it, the attention direction used, and the
term of the objective that supervises it. Stages 0--2 are the levels of the
factorization; Stage 3, the entity token, is an architectural addition on top
of it.}
\label{tab:levels-to-architecture}
\end{table*}

\begin{itemize}
\item a hierarchical architecture that composes Transformers along the levels
  of data organization: a causal encoder learns temporal patterns
  autoregressively within transactions grouped by categorical attributes, and a
  bidirectional encoder aggregates them into entity-wide representations;
\item amounts modeled numerically rather than discretized, preserving
  additivity across hierarchy levels, and an objective that trains the group
  forecasts toward one consistent scenario per quantile level, rather than
  leaving consistency to post-hoc reconciliation;
\item an evaluation of the single pretrained model, without fine-tuning,
  across five downstream tasks in two regimes: three read by direct inference
  from its predictions, and two (churn, fraud) by probing its learned
  embeddings;
\item a comparison against classical, tabular-foundation, and
  relational-foundation baselines, in which HAT-GPT-S matches the strongest
  baseline at the group level and exceeds all three at the entity level, while
  learning representations that transfer across tasks.
\end{itemize}

Five lines of work bear on this design.
Tabular foundation models
\cite{yin2020tabert,zhu2023xtab,hollmann2022tabpfn,ma2025tabdpt}
target generic tables and rely on capacity rather than encoded structure.
Finance-specific LLMs \cite{wu2023bloomberggpt,yang2023fingpt} target text;
transaction models
\cite{padhi2021tabular,dou2025transactiongpt,braithwaite2025nuformer,ostroukhov2026pragma,skalski2023towards,yeh2026treasure}
model payment histories as flat, event-level sequences, leaving any hierarchy
to be learned from data; rolling such a model forward to a month of
card-level spend is possible in principle, but that quantity is not what its
objective optimizes.
Hierarchical forecasting with reconciliation
\cite{hyndman2011hierarchical,wickramasuriya2019mint,panagiotelis2023probabilistic}
fits marginals and then corrects them linearly so that sums agree: it enforces
the sum alone, on forecasts that were never trained jointly.
End-to-end coherent methods
\cite{rangapuram2021hiere2e,han2021sharq,kamarthi2023profhit,olivares2024dpmn}
learn coherence during training, but assume one summing matrix shared by all
series and long histories for the same set of series; neither holds here,
where each card is its own hierarchy over a card-specific, open-vocabulary set
of group keys, so no per-hierarchy covariance or summing
matrix is readily available.
Joint probabilistic forecasters \cite{salinas2019gpvar,drouin2022tactis}
obtain consistent scenarios by sampling from a learned joint distribution, at
a cost that grows with samples, groups, and entities. HAT-GPT-S instead emits one candidate scenario per quantile level in a single forward pass, at
no additional sampling cost (\Cref{sec:methodology}).

\section{Method}
\label{sec:methodology}

In transaction modeling, the usual factorization is flat: autoregressive
across the event sequence and conditionally independent within each
transaction's fields \cite{padhi2021tabular,dou2025transactiongpt}, which
discards the grouping structure of the data. We instead condition on categorical
transaction attributes to define coherent groupings, then factorize differently at
each level of the resulting hierarchy: autoregressively within groups and
conditionally independently across groups given a shared entity representation.
We state the prediction problem in its general form, recast it in the grouped
form that replaces the flat one, identify four mechanisms by which conditioning
on the grouping helps, and develop the factorization and the architecture that
realize it. We then place the formulation on the range of temporal
granularities, specialize the prediction target to amounts, define scenario
consistency as the property we ask of the group forecasts, and give the
objective that rewards it.

\begin{table*}[t]
\centering
\small
\begin{tabular}{@{}lccc@{}}
\toprule
 & \textbf{A: Macro} & \textbf{B: Hybrid} & \textbf{C: Micro} \\
 & aggregated $\to$ aggregated & transactions $\to$ aggregated & transactions $\to$ transaction \\
 & \emph{horizon: weeks--months} & \emph{horizon: weeks--months} & \emph{horizon: next event} \\
\midrule
\multicolumn{4}{@{}l}{\emph{Methodology}} \\
Input tokens (complement $\mathbf{y}^{\bar{G}}$) & period aggregates & transactions & transactions \\
Target under factorization & next period aggregate of $\mathbf{y}^{\bar{G}}$ & next period aggregate of $\mathbf{y}^{\bar{G}}$ & next transaction $\mathbf{y}^{\bar{G}}$ \\
Encoder, Stages 0--3 & \checkmark & \checkmark & \checkmark \\
Additive output $\hat{\mathbf{s}}^{q}$, $\mathcal{L}_{\text{agg}}$ (amount target) & \checkmark & \checkmark & -- \\
\midrule
\multicolumn{4}{@{}l}{\emph{Experimental evaluation}} \\
Target instantiated & period amount & -- & -- \\
Five downstream tasks, ablations & \checkmark & -- & -- \\
\bottomrule
\end{tabular}
\caption{Three types of prediction problems, distinguished by observation
unit, that place the problem addressed here and the one addressed by prior
transaction models on one axis: flat event-level models
\cite{padhi2021tabular,dou2025transactiongpt,braithwaite2025nuformer,ostroukhov2026pragma}
are one way of addressing problem C; our experiments cover problem A, and our
methodology applies to all three. Check marks indicate coverage: which components of the
methodology apply to a problem type, and which problem types the experiments
cover. The grouped target \eqref{eq:grouped-target}, its factorization
\eqref{eq:hier-fact-general}, and the encoder are stated over the full
observation and hold in every configuration; the additive output
and the aggregate objective require an amount target over a common horizon,
satisfied by A and B. B's evaluation is the direct extension left to future
work; C, whose target has no common horizon, is out of scope.}
\label{tab:scope}
\end{table*}

\paragraph{Problem.}
We model the history of a single \emph{entity} (user, account, card, or merchant)
as a time-ordered sequence $\mathbf{y}_{1:n}$ of observations
$\mathbf{y}_i = (a_i, m_i, c_i, \ell_i, \tau_i, \ldots)$, where $a_i$ is
the amount and the remaining fields (e.g., merchant, category,
channel, timestamp) provide context. An observation is a single transaction
or an aggregate of one group's transactions over a period
(\Cref{tab:scope}; formalized in \Cref{app:arch-details}); input and
target may use different units. In its general form the task is to
approximate $p_\theta(\mathbf{y}_{n+1:n+T} \mid \mathbf{y}_{1:n})$ for a horizon
of $T$ future observations, where $T$ counts target units, each a transaction or
a period aggregate. Throughout, we use no exogenous covariates and fix $T=1$.
This form leaves open what counts as the next observation, and the
flat factorization answers with the next event in the recorded stream. We
instead restructure the target by conditioning on a grouping
$G : \mathcal{Y} \to \mathcal{V}_G$ that maps each transaction to a group key
drawn from its categorical attributes (merchant, category, channel, or a
combination of them). Writing $\mathbf{y}_i = (\mathbf{y}_i^{G}, \mathbf{y}_i^{\bar{G}})$
for the split into the grouping attributes $\mathbf{y}_i^{G} = G(\mathbf{y}_i)$
and the \emph{complement} $\mathbf{y}_i^{\bar{G}}$, the remaining fields,
applying $G$ to the history partitions it into $K$
subsequences $\mathbf{s}_1, \ldots, \mathbf{s}_K$ with keys $g_1, \ldots, g_K$
and lengths $n_1, \ldots, n_K$, and conditioning on $G(\mathbf{y}_{n+1}) = g_k$
restricts the prediction to group~$k$. Every observation of group $k$ carries
the key $g_k$, so its $r$-th observation is $(g_k, \bar{\mathbf{y}}^{k}_{r})$,
where $\bar{\mathbf{y}}^{k}_{r}$ is its complement. The key is given rather than
predicted, so only the complements are modeled. The target is therefore not a
contiguous block of the global sequence but the group-indexed set of next
complements, one per observed group,
\begin{equation}\label{eq:grouped-target}
  p_\theta\bigl(\{\bar{\mathbf{y}}^{k}_{n_k+1}\}_{k=1}^{K} \mid \mathbf{y}_{1:n},\, G\bigr),
\end{equation}
where $\bar{\mathbf{y}}^{k}_{n_k+1}$ is the complement of the next observation of
group $k$, whose key is $g_k$.

\paragraph{Why conditioning helps.}
Writing $\mathbf{Y}$ for the random variable underlying $\mathbf{y}$, with
$\mathbf{Y}_{n+1} = (\mathbf{Y}_{n+1}^{G}, \mathbf{Y}_{n+1}^{\bar{G}})$ its
group-defining and complement components, the entropy chain rule gives
\begin{multline*}
  H(\mathbf{Y}_{n+1} \mid \mathbf{Y}_{1:n})
  = \underbrace{H(\mathbf{Y}_{n+1}^{G} \mid \mathbf{Y}_{1:n})}_{\text{group assignment}} \\
  + \underbrace{H(\mathbf{Y}_{n+1}^{\bar{G}} \mid \mathbf{Y}_{n+1}^{G}, \mathbf{Y}_{1:n})}_{\text{complement given group}}.
\end{multline*}
Conditioning on $G$ helps through four complementary mechanisms:
\begin{enumerate}
\item[\textbf{(i)}] \textbf{Information gain}: the realized group key carries signal
  beyond a lossy input embedding (e.g., grouping by exact merchant identity while the
  input embeds only a coarser category code), formally
  $I\bigl(\mathbf{Y}_{n+1:n+T}; G(\mathbf{Y}_{n+1:n+T}) \mid \tilde{\mathbf{Y}}_{1:n}\bigr) > 0$
  for the embedded input $\tilde{\mathbf{Y}}_{1:n}$.
\item[\textbf{(ii)}] \textbf{Target simplification}: eliminating the first term above,
  so the model need not predict group membership.
\item[\textbf{(iii)}] \textbf{Noise reduction}: discarding the largely uninformative
  between-group interleaving order: writing the history as the within-group
  subsequences $\{\mathbf{S}_k\}_{k=1}^K$ plus the interleaving order $\sigma$,
  this holds whenever the complement is approximately independent of $\sigma$
  given the subsequences,
  $\mathbf{Y}_{n+1}^{\bar{G}} \perp\!\!\!\perp \sigma \mid g_k, \{\mathbf{S}_k\}_{k=1}^K$.
\item[\textbf{(iv)}] \textbf{Capacity allocation}: a factored architecture with
  dedicated per-group representation and a separate cross-group stage.
\end{enumerate}
In practice, batch-processed recurring charges can appear in a different
sequential order from month to month, and settlement delays or authorization
holds shift a recorded timestamp away from the underlying economic event, so
the between-group interleaving order that (iii) discards is rarely
informative to begin with. Mechanisms (i)--(ii) lower the theoretical
prediction-difficulty bound; (iii)--(iv)
determine how efficiently a finite model approaches it. Conditioning on $G$ realizes (i) and (ii) by
construction in every type of prediction problem here, since the group key
is always given rather than predicted; the experiments realize (iii) and (iv).

\paragraph{Architecture.}
The architecture (\Cref{fig:architecture}) realizes the factorization in three
stages: grouping (Stage~0), within-group causal encoding (Stage~1), and
cross-group bidirectional set encoding (Stage~2); a fourth, the entity token
(Stage~3), adds a dedicated entity representation on top without changing the
factorization and is introduced below. Transaction histories carry temporal
order \emph{within} a group but none \emph{across} groups, an exchangeable set, so
attention direction is aligned to each level, inverting the more common pattern of
bidirectional within-unit encoding followed by causal cross-unit modelling.

Writing $\pi_k(r)$ for the global index of the $r$-th transaction of group $k$
in timestamp order, the subsequences of \Cref{eq:grouped-target} are
$\mathbf{s}_k = (\mathbf{y}_{\pi_k(1)}, \ldots, \mathbf{y}_{\pi_k(n_k)})$ with
$\sum_{k} n_k = n$ (Stage~0, \Cref{fig:architecture};
\Cref{app:arch-details}). The model factorizes the
grouped target \eqref{eq:grouped-target} as
\begin{multline}\label{eq:hier-fact-general}
  p\bigl(\{\bar{\mathbf{y}}_{n_k+1}^k\}_{k=1}^{K} \mid \mathbf{y}_{1:n},\, G\bigr) \\
  = \prod_{k=1}^{K}
    p\bigl(\bar{\mathbf{y}}_{n_k+1}^k \mid \bar{\mathbf{y}}_{1:n_k}^k,\, g_k,\, \mathbf{h}\bigr).
\end{multline}
The factorization embodies one structural assumption per stage. Across groups
(Stage~2),
$\bar{\mathbf{y}}_{n_k+1}^{k}$ and $\bar{\mathbf{y}}_{n_{k'}+1}^{k'}$ are \emph{conditionally}
independent given a shared entity representation
$$\mathbf{h} = \mathrm{BiAttn}(\{\mathbf{e}_{\mathbf{s}_1}, \ldots,
\mathbf{e}_{\mathbf{s}_K}\}),$$ bidirectional attention over the Stage~1
subsequence embeddings, so cross-group dependence is carried by $\mathbf{h}$
rather than assumed away.

Cross-group structure in payment data is real but operates at the summary level,
not through individual transaction orderings: budget constraints, anticipation of
recurring obligations, and co-occurrence patterns (restaurant and parking charges
in the same window) are genuine dependencies, yet fuzzy, bidirectional, and
driven by a holistic view of income and commitments rather than by sequential
depletion. Bidirectional attention over group embeddings (Stage~2) matches this:
it can read ``salary normal, rent shows a missed payment, discretionary unusually high'' without imposing a temporal order between groups.

Within a group (Stage~1), prediction conditions on the
preceding within-group history by causal attention, giving
$$p(\mathbf{s}_k \mid g_k) = \prod_{r} p(\bar{\mathbf{y}}_r^k \mid
\bar{\mathbf{y}}_{1:r-1}^k,\, g_k).$$ The within-group states are computed causally
without $\mathbf{h}$, which is formed from them; $\mathbf{h}$ enters only each
group's final-step prediction, read from its Stage~2 output position, as
in \Cref{eq:hier-fact-general}. \Cref{tab:levels-to-architecture} maps the
Stages 0--2 of the factorization, and Stage 3, the entity token introduced next,
to the assumption each encodes, the architecture that realizes it, and the
objective term that supervises it.

A learnable entity token $\mathbf{e}_0$ prepended to the group embeddings
supplies a dedicated entity representation $\mathbf{h}_{\text{entity}}$ at its
output position, leaving the conditional-independence structure unchanged
(\Cref{app:arch-details}). Because groups are predicted conditionally
independently, point estimates are
per-group marginals that need not form one consistent scenario of the entity, and
the residual inconsistency cannot be repaired at decode time; it is addressed by
the objective instead, after the target is specialized next.

\begin{table*}[t]
\centering
\small
\begin{tabular}{@{}l | rr | rr | rr | rr | rr@{}}
\toprule
\multirow{2}{*}{Model}
  & \multicolumn{2}{c|}{Cashflow} & \multicolumn{2}{c|}{Activity}
  & \multicolumn{2}{c|}{Trend} & \multicolumn{2}{c|}{Churn}
  & \multicolumn{2}{c}{Fraud} \\
\cmidrule(lr){2-3}\cmidrule(lr){4-5}\cmidrule(lr){6-7}\cmidrule(lr){8-9}\cmidrule(lr){10-11}
  & sMAPE$_{\text{G}}\,\downarrow$ & sMAPE$_{\text{E}}\,\downarrow$
    & F1$_{\text{G}}\,\uparrow$ & MAE$_{\text{E}}\,\downarrow$
    & F1$_{\text{G}}\,\uparrow$ & F1$_{\text{E}}\,\uparrow$
    & ROC$\,\uparrow$ & PR$\,\uparrow$
    & ROC$\,\uparrow$ & PR$\,\uparrow$ \\
\midrule
  \textbf{XGBoost}
      & 0.7589 & 1.2974
      & 0.4939 & 22.7197
      & 0.6633 & 0.3781
      & 0.8176 & 0.0921
      & 0.8828 & 0.0091 \\
  \textbf{TabDPT}
      & 0.5683 & 1.0419
      & 0.5499 & 14.5737
      & 0.6977 & 0.4726
      & 0.7947 & 0.0795
      & 0.7898 & 0.0021 \\
  \textbf{KumoRFM-2}
      & 0.2683 & 0.9666
      & 0.6911 & 3.8362
      & 0.7644 & 0.5249
      & 0.8452 & 0.1008
      & 0.8655 & 0.0051 \\
  \textbf{HAT-GPT-S (Stage 1)}
      & \textbf{0.2391} & 0.7435
      & 0.6871 & 5.1444
      & 0.7538 & 0.5166
      & 0.8365 & 0.0963
      & 0.8372 & 0.0043 \\
  \textbf{HAT-GPT-S}
      & 0.2491 & \textbf{0.4591}
      & \textbf{0.7190} & \textbf{2.8402}
      & \textbf{0.7785} & \textbf{0.6785}
      & \textbf{0.8630} & \textbf{0.1303}
      & \textbf{0.8971} & \textbf{0.0219} \\
\bottomrule
\end{tabular}
\caption{Downstream-task performance. Subscripts G and E denote group and
entity level. Direct-inference tasks
(cashflow, activity, trend) are read by direct inference from each model's grouped
predictions. Representational tasks (churn,
fraud) use an XGBoost classifier on embeddings, or on handcrafted
features for models that emit none, while TabDPT and KumoRFM-2 predict in-context; churn uses the primary label definition (\Cref{apx:churn-def}). Group-level sMAPE is computed over all group-months; the $0/0$ term for a zero prediction on a zero target is defined as zero error (\Cref{apx:metrics}). Best value per metric in bold.}
\label{summary-table}
\end{table*}

\begin{table*}[t]
\centering
\small\setlength{\tabcolsep}{4pt}
\begin{tabular}{@{}l | cccc | rr | rr | rr@{}}
\toprule
\multirow{2}{*}{Model}
  & \multicolumn{4}{c|}{Components}
  & \multicolumn{2}{c|}{Cashflow}
  & \multicolumn{2}{c|}{Activity}
  & \multicolumn{2}{c}{Trend} \\
\cmidrule(lr){2-5}\cmidrule(lr){6-7}\cmidrule(lr){8-9}\cmidrule(lr){10-11}
  & Stage~1 & $\mathcal{L}_{\text{agg}}$ & Stage~2 & Entity & sMAPE$_{\text{G}}\,\downarrow$ & sMAPE$_{\text{E}}\,\downarrow$ & F1$_{\text{G}}\,\uparrow$ & MAE$_{\text{E}}\,\downarrow$ & F1$_{\text{G}}\,\uparrow$ & F1$_{\text{E}}\,\uparrow$ \\
\midrule
\textbf{HAT-GPT-S (Stage 1)}
    & \checkmark &  &  &
    & \textbf{0.2391} & 0.7435
    & 0.6871 & 5.1444
    & 0.7538 & 0.5166 \\
\textbf{HAT-GPT-S (Stage 1 + $\mathcal{L}_{\text{agg}}$)}
    & \checkmark & \checkmark & &
    & 0.2459 & 0.5061
    & 0.6951 & 4.0339
    & 0.7544 & 0.6432 \\
\textbf{HAT-GPT-S (Stage 1+2)}
    & \checkmark & \checkmark & \checkmark &
    & 0.2528 & 0.4764
    & 0.7164 & 2.9046
    & 0.7736 & \textbf{0.6833} \\
\textbf{HAT-GPT-S}
    & \checkmark & \checkmark & \checkmark & \checkmark
    & 0.2491 & \textbf{0.4591}
    & \textbf{0.7190} & \textbf{2.8402}
    & \textbf{0.7785} & 0.6785 \\
\bottomrule
\end{tabular}
\caption{Architecture ablation on the direct-inference tasks, adding one component at a time. Left-hand columns mark the components of each variant: the causal within-group encoder (Stage~1), the aggregate quantile loss, bidirectional cross-group attention (Stage~2), and the entity token. Subscripts G and E denote group and entity level. Best value per metric in bold.}
\label{tab:ablation}
\end{table*}

\paragraph{Temporal Granularity.}
The formulation above is not tied to one temporal granularity: it is stated
for a range of granularities, from aggregated group summaries to individual,
event-level transactions. Aggregation does not make the modeling problem simple: period
totals are zero-inflated and heavy-tailed, each card has up to hundreds of
groups observed for twelve periods over an open merchant vocabulary, groups
depend on one another, and their forecasts must stay consistent at the entity
level. \Cref{tab:scope}
orders three types of prediction problems along this range for orientation.

A and B share
the period-level target and therefore the same long-horizon supervision: the
model must encode recurring obligations and budget dynamics that unfold over
weeks to months, and the target is the quantity consumed downstream. We take
that target to be the period amount: writing $a_r^k = a_{\pi_k(r)}$ for the
amount of the $r$-th element of $\mathbf{s}_k$, the target unit specializes
from the complement $\bar{\mathbf{y}}^{k}_{n_k+1}$ to the scalar
$a^{k}_{n_k+1}$, the sum of the group's amounts over the period; the other
fields enter only as conditioning context. A aggregates the input as well, so
each element of $\mathbf{s}_k$ is a period aggregate of the complement, giving
$\mathbf{s}_k = (a_1^k, \ldots, a_{n_k}^k)$. We call A
\emph{Macro}. Conditioning on $G$ is what makes period aggregation possible
without losing the decomposition: each group's transactions are summed over
the period, so the long-horizon target is produced directly rather than by
rolling out individual events. The orderings this discards, between groups and
within a period, carry little signal for a period-level target
(mechanism~(iii); Architecture). B, which
we call \emph{Hybrid}, retains the event-level detail that A discards, at the
price of longer, irregular Stage~1 inputs. C, which we call \emph{Micro},
predicts the next transaction; flat event-level models
\cite{padhi2021tabular,dou2025transactiongpt,braithwaite2025nuformer,ostroukhov2026pragma}
are one way of addressing it. Its target has no common horizon, so the
additive output and the aggregate objective are not defined for it, and
period-level quantities are reached only by rollout. The grouped target, its factorization, and the
encoder are stated over the full observation and hold in all three
configurations; A and B differ only in the complement tokens entering Stage~1
(\Cref{app:arch-details}). The empirical study (\Cref{sec: exp-eval}) covers
configuration~A with monthly periods; B's evaluation is the direct extension and is left to
future work (\Cref{sec:conclusions}), and C, whose target has no common horizon, is outside the scope of our
study.

\paragraph{Scenario consistency.}
Amounts are additive, so group amounts sum exactly to the totals at every level
above them (sub-account, account, entity). The quantity consumed downstream is
such a total together with its decomposition, and the model is asked to produce
both at once: for each quantile level $q$ in a fixed set $Q$,
one forward pass emits a vector of group predictions
$\hat{\mathbf{s}}^{q} \in \mathbb{R}^{K}$ whose $k$-th entry is the predicted
$q$-quantile of the next amount $a^{k}_{n_k+1}$,
and the entity-level prediction at level $q$ is its sum
$\mathbf{1}^{\top}\hat{\mathbf{s}}^{q}$. Summing makes the entity forecast
\emph{additive} by construction, a property every bottom-up model shares. What
the objective below asks for is stronger: that $\hat{\mathbf{s}}^{q}$ can be
read as \emph{one} joint scenario of the entity at level $q$, so that a
downstream functional of the group vector (the total, its month-over-month
change, the number of active groups) computed from $\hat{\mathbf{s}}^{q}$
approximates the $q$-quantile of that functional. We call this property \emph{scenario consistency} (\Cref{app:coherence}). It
holds exactly when an entity's groups move together. Real entities do not
always: an entity can have a low month without every group having one, so the
objective rewards scenario consistency rather than guaranteeing it.
We therefore evaluate it empirically (\Cref{sec: exp-eval}): for the total, by
coverage at all three quantile levels (\Cref{tab:total-coverage}); for other
summaries, by their accuracy when read from the median scenario
$\hat{\mathbf{s}}^{0.5}$.

\paragraph{Objective.}
The objective has three terms, one per supervised stage: individual
subsequences, their aggregates, and entity statistics. Amounts are modeled in log space with quantile
regression \cite{koenker1978regression} rather than squared error (\Cref{app:arch-details}). The composite objective is
$$\mathcal{L}_{\text{total}} = \mathcal{L}_{\text{group}}
  + \lambda_{\text{agg}} \mathcal{L}_{\text{agg}}
  + \lambda_{\text{entity}} \mathcal{L}_{\text{entity}}.$$ For a batch with valid
groups $M$,
\begin{equation}\label{eq:group-loss}
\mathcal{L}_{\text{group}} = \max_{q \in Q} \frac{1}{|M|} \sum_{k \in M} \rho_q\big(a_{n_k+1}^k - \hat{a}_{n_k+1}^{k,q}\big)
\end{equation}
with $\rho_q$ the pinball loss over quantile set $Q$, $a_{n_k+1}^k$ the true
next-month log-amount of group $k$, and $\hat{a}_{n_k+1}^{k,q}$ its predicted
$q$-quantile, read by a linear head from the group's Stage~2 output position
(from its final Stage~1 state in the variants without Stage~2). Each training
instance is one 13-month window and scores only its final step; the twelve
rolling windows of \Cref{apx:account-sampling} supervise the prediction at
every calendar position. $\mathcal{L}_{\text{agg}}$ takes the
same form over per-entity totals, summed in amount space by inverting the
${\log(1+\cdot)}$ transform before summing. Both aggregate over $Q$ by a
\emph{maximum} rather than a mean, which suits the zero inflation of payment
amounts (\Cref{app:arch-details}). $\mathbf{h}_{\text{entity}}$ is supervised by a
linear head onto total future amount, number of active groups, and spending
entropy under a Huber loss, chosen because entity totals contain large outliers.

Quantiles are not additive: the $\tau$-quantile of $\sum_i X_i$ does not
generally equal $\sum_i Q_\tau(X_i)$, unlike the mean, whose linearity makes
group- and aggregate-level objectives consistent. The sum of per-group
$q$-quantiles equals the $q$-quantile of the total at every level only when the groups move
together, so the aggregate term asks the group outputs to form one joint
scenario at each quantile level rather than a set of independent marginals. The
group term keeps the decomposition identifiable, since the aggregate alone is
satisfied by any split of the total. Of the two, only the aggregate term is a
\emph{regularizer} in the usual sense: it is not needed for identifiability,
and it trades fit on the marginals for a property of the joint. Together they
are two constraints on one output: no set of group predictions satisfies both at every level
unless the groups are comonotonic, and $\lambda_{\text{agg}}$ sets the trade
between marginal fidelity and scenario consistency. Whether that trade
requires cross-group information sharing, or can be made by each group alone,
is tested by the ablation in \Cref{sec: exp-eval}. Additivity itself holds by
construction, because the entity forecast is the sum of the group forecasts;
what the objective pushes toward is scenario consistency of the whole vector
(\Cref{app:coherence}).

\section{Experiments}
\label{sec: exp-eval}

\paragraph{Setup.}
\label{ssec: dataset construction}%
Pre-training leverages billions of payment transactions that are not used to identify individuals and are processed in accordance with applicable privacy, security, and governance requirements. Each instance is one entity, here a card account, over one $13$-month window:
$12$ months of history predicting the $13$-th month, grouped
by account--merchant--category--point-of-sale combination (configuration~A,
\Cref{tab:scope}). Each card has up to $250$ such groups, each observed for
twelve periods; group histories are short, intermittent, and heavy-tailed,
amounts span several orders of magnitude, the group keys form an open merchant
vocabulary, and the groups of one card depend on one another, so a card's
forecasts must be read together at the entity level (\Cref{sec:methodology}).
The evaluation set uses target months and accounts disjoint from
pre-training, so neither periods nor accounts leak. Dataset scale is reported in orders of magnitude only; the sampling and
construction procedure is given in \Cref{apx:account-sampling}. Quantiles are predicted at $Q = \{0.25, 0.5, 0.75\}$; training
aggregates the pinball loss across all three by a maximum, while every
reported metric reads out the median ($q=0.5$), except the coverage of the
total in \Cref{tab:total-coverage}.

We train four variants that add one component at a time:
HAT-GPT-S (Stage 1), the causal within-group encoder alone under the group loss, which ablates the hierarchical bias;
HAT-GPT-S (Stage 1 + $\mathcal{L}_{\text{agg}}$), the same encoder trained with the aggregate term;
HAT-GPT-S (Stage 1+2), adding the cross-group encoder; and the full model, adding the entity
token and its loss. Every variant trained with the aggregate term uses the same $\lambda_{\text{agg}} = 0.1$ (\Cref{tab:hatgpts-hyperparams}). \Cref{summary-table} reports HAT-GPT-S (Stage 1) and the full model against the baselines; \Cref{tab:ablation} reports all four variants on the direct-inference tasks.

Baselines span three paradigms. XGBoost \cite{tianqi2016xgboost} (classical
tabular ML) and TabDPT \cite{ma2025tabdpt} (a tabular foundation model) are
row-wise: each sees one group's row, the full twelve-month vector of that
group, and predicts its next month, with no view of the rest of the entity. KumoRFM-2 \cite{hudovernik2026kumorfm}, a relational foundation model that treats the linked tables as a temporal graph, is not row-wise: it reads each group's monthly history together with the other groups of its entity (\Cref{apx:baselines}). All models see the same grouped data
and the same next-month per-group target; TabDPT and KumoRFM-2 do so in-context, without
fine-tuning, the others by training. Direct-inference tasks (cashflow
forecasting, spending-activity prediction, trend detection) are read from each
model's grouped predictions with no task-specific head; representational tasks
(churn, fraud) probe the learned embeddings through a downstream classifier,
against handcrafted features (FE) where a model emits none; for HAT-GPT-S
this exercises the entity-level representation of \Cref{sec:methodology} ---
the entity token where present, otherwise an aggregate of group embeddings
--- rather than a separately trained component. Entity-level
metrics are computed bottom-up for every model, by summing its group
predictions, so additivity holds for all of them by construction; what the
entity metrics compare is whether the summed vector is a plausible joint state
of the entity. The object compared is therefore the group vector, not a
separate forecast of each entity statistic. A model with one head per
statistic can answer only the statistics it was trained on; the group vector
answers any functional of the groups, including ones defined only at
evaluation time, such as the number of reactivated groups and the spend of
the five largest groups.
\Cref{app:exp-config} gives dataset construction, training settings, baselines,
metrics, and task definitions.

\paragraph{Results.}
Results are summarized in \Cref{summary-table}, which reports HAT-GPT-S
across the five tasks against XGBoost, TabDPT, and KumoRFM-2.
\Cref{app:per-task-results} adds per-task comparisons and full breakdowns.

On the direct-inference tasks HAT-GPT-S improves on the baselines, narrowly at
the group level and by wide margins at the entity level (\Cref{summary-table}).
KumoRFM-2 is the strongest baseline. At the group level it is close to HAT-GPT-S (sMAPE 0.268 against 0.249, activity F1 0.691 against 0.719). The gap opens at the entity level (sMAPE 0.967 against 0.459) and is not specific to KumoRFM-2: the Stage 1 variant, which shares our encoder and group loss but not the aggregate term, shows it too (0.744). Both sum per-group medians, and for sparse groups that sum is a poor estimate of the entity total (\Cref{tab:total-coverage}). Seeing the whole entity helps the composition and not the sum: KumoRFM-2's active-group count error (3.84) is below that of both per-group variants (5.14 and 4.03), while its total is no more accurate than theirs. The ablation shows the same split, with Stage 2 improving the count and the aggregate term the total.

\paragraph{Ablations.}
\Cref{tab:ablation} adds one component at a time. The entity metrics are
summaries of the same median group vector, not read-outs of the entity head. An
entity's total is the number of active groups times their average spend, so we
look at both: the total and the direction of its change depend on the sum
alone, while the active-group count depends on which groups are active and is
not supervised directly by the aggregate loss.

The aggregate term corrects the total. Added to the per-group encoder, with no
cross-group information, it lowers entity sMAPE from 0.7435 to 0.5061 and
raises entity trend F1 from 0.5166 to 0.6432. It also brings the summed
scenarios within 0.04 of nominal coverage at all three quantile levels
(\Cref{tab:total-coverage}), the one summary for which scenario consistency can
be tested directly (\Cref{app:coherence}). A per-group model can do this only
by shifting each group's forecast as a function of that group's own history,
which is what post-hoc reconciliation
\cite{hyndman2011hierarchical,wickramasuriya2019mint} also delivers.

Stage~2 corrects the composition. The aggregate term alone closes less than
half of the gap on the active-group count (entity MAE 5.1444 to 4.0339).
Stage~2 brings it to 2.9046, raises group-level activity F1 from 0.6951 to
0.7164, and lowers the total's pinball loss at every level. The only new input
Stage~2 gives a group is the rest of its entity.

The entity token adds little to forecasting (entity sMAPE 0.4764 to 0.4591).
Its contribution is the embedding, which raises fraud PR-AUC from 0.0085 to
0.0219 (\Cref{tab:fraud_auc_results}). These gains have a small group-level
cost: overall group sMAPE rises from 0.2391 to 0.2491.

\section{Conclusion}
\label{sec:conclusions}

HAT-GPT-S forecasts a month of spend for a whole card together with its
decomposition across transaction groups, and its objective trains the group
forecasts toward one consistent scenario per quantile level in a single forward
pass. Transactions are grouped by their categorical attributes rather
than predicted, the magnitude-aware representation keeps amounts additive, and
the conditional self-supervised objective is applied at the group and aggregate
levels at once. The ablation in \Cref{tab:ablation} places the credit unevenly.
Group-level accuracy is already reached by the per-group encoder with the
amount representation and the quantile loss. At the entity level, the aggregate term accounts for most of the gain on the
spend total it supervises. Cross-group attention roughly doubles the gain on
the active-group count, which the objective does not supervise directly. The
entity token's forecasting gains are small; its clearer evidence is the
transfer of its embeddings to fraud.

Among the remaining limitations, the grouping function $G$ is fixed rather
than learned, so the tradeoff it strikes between subsequence homogeneity and
cross-group breadth is not explored; cross-group dependence is approximated
as conditionally independent given a
shared entity state, and inputs and targets are monthly aggregates rather than
individual transactions. These limitations are not independent: extending the
model to accept raw transaction sequences as input, while keeping the same
aggregate output target (configuration~B in \Cref{tab:scope}), is the natural
first step. It supplies both the
ungrouped input that learning $G$ would require and the event-level detail
that explicit cross-group dependence would need. Estimating that dependence
is difficult from monthly per-account data alone, however, and may require
population-level co-occurrence statistics to pin down.

The same hierarchical, multi-timescale shape recurs elsewhere, in retail
demand by store and SKU, advertising spend by campaign and channel, and
metered consumption by site and tariff, and the structural prior used here,
hierarchy, grouping, and magnitude-aware amounts, could extend to them.

\section*{Acknowledgments}
We thank Olaf Lipinski for valuable contributions to the early stages of this
work, and David Sutton and Stuart Burrell for insightful comments on an earlier
draft.

\bibliography{references}

\appendix
\crefalias{section}{appendix}
\crefalias{subsection}{appendix}

\section{Architecture and Objective Details}
\label{app:arch-details}

This appendix specifies the Stage~1 input representation, the specialization
of the general factorization to amount prediction, the correspondence between
the three factorization levels and the architectural stages, the cross-group
dependency structure the set encoder is designed to capture, and the
entity-level auxiliary objective. It opens with the re-indexing of a history
into group-indexed subsequences, which fixes the notation used throughout.

\paragraph{From Global Sequence to Group-Indexed Subsequences.}

Applying $G$ to the history $\mathbf{y}_{1:n}$ (\Cref{sec:methodology})
partitions it into $K$ groups with keys $g_1, \ldots, g_K$. For each group $k$,
let $\pi_k(r)$ be the global index of its $r$-th transaction, ordered by
timestamp:
\begin{equation}
  G(\mathbf{y}_{\pi_k(r)}) = g_k
  \quad \text{for} \quad r = 1, \ldots, n_k,
\end{equation}
where $\pi_k(1) < \pi_k(2) < \cdots < \pi_k(n_k)$ and $n_k$ is the number of transactions in group $k$ and
$\sum_{k=1}^{K} n_k = n$, giving the group-$k$ subsequence
$\mathbf{s}_k = \bigl(\mathbf{y}_{\pi_k(1)},\, \ldots,\,
\mathbf{y}_{\pi_k(n_k)}\bigr)$.
Within each subsequence, we use the local index $r$ to refer to its $r$-th
element, e.g.\ the amount at within-subsequence position $r$ in group $k$ is
denoted by $a_r^k = a_{\pi_k(r)}$.
Splitting each transaction as
$\mathbf{y}_i = (\mathbf{y}_i^{G}, \mathbf{y}_i^{\bar{G}})$ into its grouping
attributes $\mathbf{y}_i^{G} = G(\mathbf{y}_i)$ and complement
$\mathbf{y}_i^{\bar{G}}$, the grouping attributes are constant within a group
($\mathbf{y}_{\pi_k(r)}^{G} = g_k$), so the informative content of
$\mathbf{s}_k$ is carried entirely by the complement
$\mathbf{y}_{\pi_k(r)}^{\bar{G}}$, which we write $\bar{\mathbf{y}}^{k}_{r}$.
This re-indexing is the formal content of the data-structuring step
illustrated in Stage~0 of Figure~\ref{fig:architecture}.

\paragraph{Observation Units and Aggregation.}
The observation units of \Cref{tab:scope} are made precise by an aggregation
map $\Phi_\Delta$ that sends the transactions of group $k$ falling in a
period $\Delta$ to one aggregate observation,
$\Phi_\Delta(\{\mathbf{y}_i : G(\mathbf{y}_i) = g_k,\ \tau_i \in \Delta\})
= (\textstyle\sum_i a_i,\, g_k,\, \Delta)$; other summaries of the complement
(e.g., transaction counts) could be carried alongside the total.
Configuration~A applies $\Phi_\Delta$ period-wise to the inputs and to the
target, B to the target only, and C to neither. Throughout, $T=1$ counts
target units: in A the target $\bar{\mathbf{y}}^{k}_{n_k+1}$ is literally the complement of
the next element of $\mathbf{s}_k$, whereas in B it is $\Phi_\Delta$ applied to a
random number of future transactions of group $k$ in the period following the
last input.

\paragraph{Input Construction.}

Conditioning on $g_k$ is realized by constructing the Stage~1 input as embedded
grouping tokens concatenated with embedded complement tokens:
\begin{multline}\label{eq:stage1-input}
  \mathbf{x}_k
  = \bigl(\,
    e(g_k^{(1)}),\, \ldots,\, e(g_k^{(n_{\mathrm{cat}})}),\; \\
    e(\bar{\mathbf{y}}^{k}_1),\, \ldots,\, e(\bar{\mathbf{y}}^{k}_{n_k})
  \,\bigr)
  \;\in\; \mathbb{R}^{(n_{\mathrm{cat}} + n_k)\times d_h},
\end{multline}
where $n_{\mathrm{cat}} = |G|$ is the number of grouping attributes and $e(\cdot)$
denotes learned embedding functions mapping each input to a vector of dimension
$d_h$.
Two embedding design choices are reflected in this construction.
First, the grouping attributes are embedded \emph{separately}: each attribute
$g_k^{(j)}$ (e.g., merchant identity, category code, POS condition code) is
mapped independently through its own embedding table, yielding
$n_{\mathrm{cat}}$ distinct tokens.
Second, the complement attributes at each timestep are embedded \emph{jointly}:
all fields of $\mathbf{y}_r^{\bar{G}}$ at position $r$ are projected together
into a single token of dimension $d_h$.
In the aggregated-input setting, the complement per timestep is the scalar
amount $a_r^k$ alone; in a transaction-level extension, it may include
additional fields such as timestamp or auxiliary features, all mapped jointly
into one token per timestep.
Stage~1 applies causal attention over $\mathbf{x}_k$, so every complement token
attends to the prepended grouping tokens (conditioning on $g_k$); the final
hidden state is the subsequence embedding $\mathbf{e}_{\mathbf{s}_k}$ passed to
Stage~2.

\paragraph{Specialization to Amount Prediction.}

Since the grouping attributes are constant within a group
(\Cref{sec:methodology}) and the aggregated-input complement reduces to
amounts alone, $\bar{\mathbf{y}}^{k}_{r} = a_r^k$ and amount is the sole
within-group prediction target. Writing
$a_r^k := \text{amount}(\mathbf{y}_r^k)$, the general
factorization~\eqref{eq:hier-fact-general} specializes to
\begin{multline}\label{eq:hier-fact-amount}
  p\bigl(\{a_{n_k+1}^k\}_{k=1}^{K} \mid G,\, \mathbf{h}\bigr) \\
  = \prod_{k=1}^{K}
    p(a_{n_k+1}^k \mid a_{1:n_k}^k,\, g_k,\, \mathbf{h}),
\end{multline}
and the within-group autoregressive factorization becomes:
\begin{equation}\label{eq:within-group-ar-amount}
  p(\mathbf{s}_k \mid g_k)
  = \prod_{r=1}^{n_k}
    p(a_r^k \mid a_{1:r-1}^k,\, g_k).
\end{equation}
As in the main text, $\mathbf{h}$ is built from the causal Stage~1 states and
conditions only the final-step prediction; it does not enter the within-group
states themselves. This removes any need to jointly model the categorical fields and their
correlations with amounts, reducing the task to conditional amount prediction
given structural context; configuration~C
(\Cref{tab:scope}) would instead predict $(a_r^k, \tau_r^k)$ or the
full object.

\paragraph{Aggregate-level loss.}

The aggregate-level term of \Cref{sec:methodology} scores the same pinball loss
against per-sequence totals rather than individual group--month amounts.
$\mathcal{L}_{\text{agg}}$ takes the identical form (Eq.~\ref{eq:group-loss}) but over per-entity \emph{totals}, summed coherently in amount space: inverting the $\log(1+\cdot)$ transform, summing, and re-applying it gives the true total $\tilde{a}_s = \log\!\big(1 + \sum_{k \in s} \operatorname{expm1}(a_{n_k+1}^k)\big)$ for entity $s$ (and analogously $\tilde{a}_s^q$ for the predicted quantiles), scored by $\rho_q(\tilde{a}_s - \tilde{a}_s^q)$.

\paragraph{Entity-level representation.}

The Stage~2 set encoder contextualizes the group embeddings, but each output
position stays tied to its group; none provides a single entity-level summary,
which downstream tasks would otherwise have to recover by pooling. We therefore
introduce a \emph{learnable entity token} $\mathbf{e}_0 \in \mathbb{R}^{d_h}$, a
trainable parameter prepended to the group embeddings before Stage~2, so its
input becomes \begin{equation}\label{eq:entity-token-input}
  \{\mathbf{e}_0,\, \mathbf{e}_{\mathbf{s}_1},\, \mathbf{e}_{\mathbf{s}_2},\,
    \ldots,\, \mathbf{e}_{\mathbf{s}_K}\}.
\end{equation}
The entity token undergoes the same bidirectional self-attention, and its output
position gives a dedicated entity-level representation
\begin{equation}\label{eq:entity-embedding}
  \mathbf{h}_{\text{entity}}
  = \mathrm{BiAttn}\bigl(\{\mathbf{e}_0,\,
      \mathbf{e}_{\mathbf{s}_1}, \ldots,
      \mathbf{e}_{\mathbf{s}_K}\}\bigr)_{\,0},
\end{equation}
where subscript~$0$ is the entity-token position; the remaining $K$ positions
serve as group-level representations as before. The entity token leaves the
cross-group conditional-independence structure (\Cref{sec:methodology})
unchanged, adding a complementary, learned aggregation trained, by the loss that
follows, to encode entity-wide information.

\paragraph{Entity-level loss.}

The entity-level representation $\mathbf{h}_{\text{entity}}$ (\Cref{sec:methodology}) is trained through auxiliary prediction targets defined at the level of the
entity as a whole. A linear prediction head maps the entity embedding to a vector of entity-level predictions:
\begin{equation}\label{eq:entity-pred}
  \hat{\mathbf{c}} = W_{\text{entity}}\, \mathbf{h}_{\text{entity}} + b_{\text{entity}},
  \qquad \hat{\mathbf{c}} \in \mathbb{R}^{N_c},
\end{equation}
where $N_c$ is the number of entity-level targets. In the present instantiation, three targets are used ($N_c = 3$):
\begin{enumerate}
  \item \textbf{Total future amount}: the log-transformed sum of amounts across all active groups in the prediction horizon, $c_{\text{spend}} = \log(1 + \sum_{k} A_k)$, where $A_k$ is the total amount in group~$k$ during the target period;
  \item \textbf{Number of active groups}: the log-transformed count of groups with non-zero activity in the prediction horizon, $c_{\text{groups}} = \log(1 + |\{k : A_k > 0\}|)$;
  \item \textbf{Spending entropy}: the Shannon entropy of the spending distribution across active groups, $c_{\text{entropy}} = -\sum_{k} p_k \log p_k$, where $p_k = A_k / \sum_{k'} A_{k'}$ for active groups.
\end{enumerate}
These targets capture complementary aspects of entity-level behavior: the overall
magnitude of future activity, the breadth of engagement across groups, and the
concentration or diversification of spending.

The entity-level loss uses the Huber (smooth L1) function:

\begin{equation}
\mathcal{L}_{\text{entity}} = \frac{1}{B} \sum_{b=1}^{B} \text{SmoothL1}(\mathbf{c}_b, \hat{\mathbf{c}}_b)
\end{equation}

where:
\begin{equation}
\text{SmoothL1}(x, \hat{x}) = \begin{cases}
\frac{1}{2}(x - \hat{x})^2 & \text{if } |x - \hat{x}| < 1 \\
|x - \hat{x}| - \frac{1}{2} & \text{otherwise}
\end{cases}
\end{equation}

Huber loss is chosen because entity-level totals can exhibit large outliers that mean squared error would over-weight, while its smoothness at zero provides better gradients than MAE for near-correct predictions.

\paragraph{Why log-space quantile regression.}
Amounts are modeled in log space with quantile regression rather than squared
error: the log transform spans the many orders of magnitude of transaction
amounts, and quantile loss is robust to the heavy tails typical of payments while
preserving the ordering and scale needed for aggregation. The composite loss pushes
the aggregated statistics of the group-level predictions toward the observed
totals and supplies direct supervision at the levels where the factorization makes
its independence assumptions.

In \eqref{eq:group-loss}, $Q = \{q_1, \ldots, q_m\}$ is the quantile set, $|M|$
the number of valid groups in the batch, and
$\rho_q(u) = u\,(q\,\mathbb{1}_{u \geq 0} + (q-1)\,\mathbb{1}_{u < 0})$ the
pinball loss. Both the group and aggregate terms aggregate over $Q$ by a maximum
rather than a mean, which suits the zero-inflation of payment amounts: most
group--timestep pairs are inactive, so the lower quantiles are near-trivially zero
and averaging would let the model coast on them while the informative upper
quantiles stay miscalibrated. The maximum instead targets the single worst-fit
quantile, so the loss is small only when every quantile is well predicted.

\paragraph{Point estimates at inference.}
At inference we report a single point estimate per group rather than integrating
over the predictive distribution. Because the model is trained by quantile
regression and emits quantiles directly (not a density), the point estimate is
the median head ($q=0.5$). For each group $g_k$,
\begin{equation}
\hat{a}_{n_k+1}^k = Q_{0.5}\bigl(a \mid a_{1:n_k}^k,\, g_k,\, \mathbf{h}\bigr),
\end{equation}
where $Q_{0.5}(\cdot)$ is the model's median quantile head. Minimizing the pinball loss at $\tau=0.5$ is
equivalent to minimizing mean absolute error, so this head targets the
\emph{conditional median}, a point estimate robust to the heavy right tail of
payment amounts. For monthly aggregates we predict a single step and do not
roll the median forward over long horizons: with sparse groups the median path
collapses to zero and point-estimate feedback compounds. This is a choice for
the monthly setting, not a property of the architecture.

\section{Additivity, Scenario Consistency, and Reconciliation}
\label{app:coherence}

This appendix makes precise the distinction the main text relies on and
places the objective against the hierarchical forecasting literature.

\paragraph{Two properties.}
Write $X=(X_1,\ldots,X_K)$ for an entity's next-month group amounts and
$T=\mathbf 1^\top X$ for its total. A forecast $\hat s\in\mathbb R^K$ is
\emph{additive} if the entity forecast equals $\mathbf 1^\top\hat s$; under
bottom-up aggregation this is an identity, and every model in
\Cref{summary-table} satisfies it. A forecast is \emph{scenario-consistent} at
level $q$ for a class of downstream functionals $\mathcal F$ if
$f(\hat s)=Q_q\big(f(X)\big)$ for every $f\in\mathcal F$. The two properties
differ in kind. Additivity is a structural identity about the forecast and
says nothing about its accuracy; it is what the hierarchical forecasting
literature calls coherence \cite{hyndman2011hierarchical}. Scenario
consistency, by contrast, cannot be read off $\hat s$ alone: it relates the
forecast to the distribution of $X$. It asks that, for each functional $f$ of
interest, the value $f(\hat s)$ computed from the forecast vector be the
$q$-quantile of the random variable $f(X)$, so that over many entities the
realized $f(X)$ falls below $f(\hat s)$ a fraction $q$ of the time; this is
the coverage property measured below for the total. For the single functional
$f(x)=\mathbf 1^\top x$ it says that the summed group forecast is the
$q$-quantile of the total; for the class of all componentwise non-decreasing
functionals it says that $\hat s$ is one joint $q$-scenario of the entity
rather than $K$ separately calibrated marginals. The definition is an
idealization: for that class it holds exactly only when $X$ is comonotonic. The objective rewards it. For the total it can be tested at every level, and
the coverage below does so. The entity metrics of \Cref{sec: exp-eval} instead
score the median scenario as a point forecast of three functionals of the same
vector: the total, the direction of its month-over-month change, and the number
of active groups. The first two are functions of the total alone, so a model
that gets the sum right gets them right; the count is not, so it is the one
metric that tests the decomposition and not only the sum. The ablation shows exactly this
split: the aggregate term alone recovers most of the entity sMAPE and trend
gains and less than half of the count gain.

\paragraph{Reconciliation delivers additivity.}
Linear reconciliation
\cite{hyndman2011hierarchical,wickramasuriya2019mint} fits marginal forecasts
and applies a linear map $P$ so that sums agree. For any functional that is not
a function of the total alone, two base forecasts can have identical
reconciled totals and different values of $f$, so reconciliation constrains
the sum and nothing else about the joint state. Its probabilistic extension
\cite{panagiotelis2023probabilistic} needs samples or a Gaussian assumption at
every level. In addition, the covariance that trace minimization requires is
estimated from residuals of a fixed hierarchy; here each entity is its own
hierarchy with up to 250 leaves and twelve observations, so that covariance is
singular and the method is undefined without reducing it to weighted least
squares. Bottom-up aggregation is the one reconciliation whose preconditions
hold, and every baseline in \Cref{summary-table} receives it.

\paragraph{End-to-end coherent methods assume a fixed hierarchy.}
Learning coherence, in the additive sense, during training is established for
hierarchies shared by all series: by projecting samples onto the coherent
subspace \cite{rangapuram2021hiere2e}, by tying each parent's forecast to its
children's with a soft penalty \cite{han2021sharq}, through soft distributional
consistency penalties \cite{kamarthi2023profhit}, or through
coherent-by-construction joint distributions \cite{olivares2024dpmn}. All
require one summing matrix, forecasts at every level of the hierarchy, and the
same set of series over a long history. None of these objects exists for
per-entity hierarchies over an open merchant space. The aggregate term also
differs in kind from the regularizer of \citet{han2021sharq}, who fit a
forecaster to each parent and penalize its distance from the sum of its
children. Here no parent forecast exists: at each quantile level $q$, the
bottom-up sum of the leaf $q$-quantiles is itself scored against the realized
total, so the term fits data rather than reconciling two forecasts. And because
the sum is of marginal $q$-quantiles, it states the comonotonic condition of the
next paragraph directly, instead of deriving the aggregate from a learned joint
distribution \cite{rangapuram2021hiere2e,olivares2024dpmn}.

\paragraph{What the aggregate loss asks for.}
For comonotonic $X$, that is, all groups at the same quantile level together,
the $q$-quantile of the sum equals the sum of the $q$-quantiles
\cite{dhaene2002comonotonicity}, and for any componentwise-monotone functional
the $q$-quantile of $f(X)$ equals $f$ of the vector of marginal quantiles.
Scoring $\mathbf 1^\top\hat s^{q}$ against $Q_q(T)$ therefore rewards group
outputs that form one joint $q$-scenario, and the group term pins down the
decomposition that the aggregate alone leaves free. A per-group model can
satisfy the aggregate term only by shifting its marginals as a function of
each group's own history, so it can match the total on average but cannot
be scenario-consistent for a functional whose quantile depends on how groups co-move. A
model whose group outputs condition on a shared entity state can.

\paragraph{Scenarios without sampling.}
Joint probabilistic forecasters \cite{salinas2019gpvar,drouin2022tactis}
produce consistent scenarios by drawing many samples from a learned joint
distribution, at a cost in samples times groups times entities, and the
attentional copula of \citet{drouin2022tactis} is the closest in spirit since
its dependence model is also amortized across series. HAT-GPT-S emits, for each
quantile level, one complete configuration of all groups whose sum is trained
to be the $q$-quantile of the total, in a single deterministic pass. The cost of
this choice is that a fixed set of quantile levels is not a distribution over
functionals; its benefit is that every consumer of the forecast reads the same
object at every level.

\paragraph{Coverage of the total.}
The entity metrics read the median scenario as a point forecast. The lower
and upper heads allow one further test, on the total, since the summed
scenario $\mathbf 1^\top\hat s^{q}$ is trained to be the $q$-quantile of $T$
at every level. On the test set (three target months),
\Cref{tab:total-coverage} reports the share of entities whose realized total
lies strictly below the summed scenario and the share for which it does not
exceed it; the two differ by the share of exact ties, and the scenario is
calibrated when $q$ lies between them. Coverage cannot rank two variants that
both contain $q$, so the table adds the pinball loss of the summed scenario
against the realized total. Without the aggregate term the total reads low at
the lower and median levels. With it, coverage is within 0.04 of nominal at
every level for all three variants, and Stage~2 lowers the pinball loss at
every level. With Stage~2 the lower scenario reads slightly high and the
upper slightly low, so the band between them is somewhat narrow: it contains
44\% and 47\% of realized totals for Stage~1+2 and the full model, against a
nominal 50\%. Coverage alone does not identify the better forecast, since a scenario that ignores the entity and assigns every entity the same wide band can meet it, whereas the pinball loss is a proper score that also rewards how closely each quantile tracks the individual entity; Stage 2 lowers it at every level (0.311 to 0.271, 0.343 to 0.310, 0.288 to 0.274) and the full model lowers it further, so the summed scenarios become sharper and more entity-specific even where their coverage sits slightly off nominal. For the other functionals the target of the definition is
attainable only under comonotonicity, so a miss there cannot be told apart
from a property of the data; they are evaluated at the median as point
forecasts (\Cref{tab:ablation}).

\begin{table*}[t]
\centering
\small
\begin{tabular}{lcccccc}
\toprule
& \multicolumn{2}{c}{$q=0.25$} & \multicolumn{2}{c}{$q=0.50$} & \multicolumn{2}{c}{$q=0.75$} \\
\cmidrule(lr){2-3}\cmidrule(lr){4-5}\cmidrule(lr){6-7}
Model & Coverage & Pinball$\,\downarrow$ & Coverage & Pinball$\,\downarrow$ & Coverage & Pinball$\,\downarrow$ \\
\midrule
HAT-GPT-S (Stage 1) & .136--.173 & 1.009 & .163--.304 & 0.497 & .649--.750 & 0.286 \\
HAT-GPT-S (Stage 1 + $\mathcal{L}_{\text{agg}}$) & .255--.396 & 0.311 & .497--.635 & 0.343 & .664--.770 & 0.288 \\
HAT-GPT-S (Stage 1+2) & .270--.414 & 0.271 & .483--.624 & 0.310 & .582--.715 & 0.274 \\
HAT-GPT-S & .266--.413 & 0.257 & .469--.613 & 0.300 & .604--.735 & 0.265 \\
\bottomrule
\end{tabular}
\caption{The summed scenario as a forecast of the entity total at each
quantile level. Coverage is the share of entities whose realized total lies
strictly below the summed scenario (left endpoint) or does not exceed it
(right endpoint); the scenario is calibrated when $q$ lies within the
interval, whose width is the share of exact ties. Pinball loss is computed on
the $\log(1+\cdot)$ scale and is comparable within a level only.}
\label{tab:total-coverage}
\end{table*}

\section{Experimental Configuration Details}
\label{app:exp-config}

\subsection{Account Sampling}
\label{apx:account-sampling}

To avoid materializing and sampling individual transactions from the much larger payment-network dataset, we sample \emph{accounts} directly with an inclusion probability that approximates uniform transaction-level sampling. Let each account $i$ have annual transaction count $w_i$, $W$ the total annual transaction count across all accounts, and $N$ the target number of transactions to draw; account $i$ is included with probability
\[
p_i = 1 - \left(1 - \frac{w_i}{W}\right)^{N}
     \approx 1 - \exp\!\left(\frac{-N w_i}{W}\right),
\]
the approximation holding for very large transaction populations, so higher-activity accounts are proportionally more likely to be selected without materializing a transaction-level sample.

\begin{table*}[t]
    \centering
    \begin{tabular}{c|c|c|c|c|c}
    \toprule
    Window & \multicolumn{4}{c|}{Input months} & Target month \\
    \midrule
       1 & Month~1 & Month~2 & Month~3 & \ldots & Month~13 \\
       2 & Month~2 & Month~3 & Month~4 & \ldots & Month~14 \\
       \vdots & \vdots & \vdots & \vdots & \ldots & \vdots \\
       12 & Month~12 & Month~13 & Month~14 & \ldots & Month~24 \\
    \bottomrule
    \end{tabular}
    \caption{The rolling window dataset generation strategy. Each of the input months contributes (aggregated) input features, with the target month providing the prediction targets. HAT-GPT-S is trained on all 12 rolling windows; each entity contributes one training instance per window.}
    \label{tab: sampling}
\end{table*}

\paragraph{Dataset fields.}
Each sampled transaction carries four categorical fields (account identifier, merchant identifier, merchant-category code, point-of-sale condition code) and
the numerical transaction amount. Accounts with more than $10{,}000$ transactions
in the trailing $12$ months are excluded as non-representative. The data is de-identified and processed with safeguards designed to protect individual privacy and is not used to identify specific individuals. \Cref{apx:baselines} gives the comparison protocol, including the
sense in which the direct-inference tasks are zero-shot.

\paragraph{Dataset construction.}
Each instance is one entity over a $13$-month window: for each of its groups,
twelve consecutive months of history as input and the following month as target. Categorical fields
are encoded from $1$ to their cardinality ($0$ for unknown) and amounts
log-transformed\footnote{The \texttt{log1p} transformation is used, preserving values of $0$, \eg no spending in the next month.}; for each account, transactions are grouped by categorical-field
combination (account--merchant--category--point-of-sale) and month, then summed
within each group--month to form the instance (see \Cref{sec:methodology}).
Accounts are sampled from the $12$-month historical window rather than the target
month, guaranteeing a non-empty history, and rolling windows are computed per
target month across all twelve calendar months to avoid seasonal bias. Training
targets span twelve consecutive calendar months, with windows reaching one
further month back, giving 12 distinct rolling windows (visualized in
\Cref{tab: sampling}). The evaluation dataset uses the same
procedure but with target months and account identifiers disjoint from
pretraining, preventing both temporal and account-level leakage.

\subsection{HAT-GPT-S Training}
\label{apx:hatgpts-training}

All HAT-GPT-S variants are trained with Adam \cite{DBLP:journals/corr/KingmaB14} using a hidden dimension
$h_{\mathrm{dim}}=192$. Hyperparameters for the final (full) HAT-GPT-S model are given in \Cref{tab:hatgpts-hyperparams}. The aggregate weight $\lambda_{\text{agg}}=0.1$ was chosen because larger values destabilized training: the aggregate term is invariant to redistributing amount among an entity's groups, and in log space its gradient concentrates on the largest groups, so weighting it heavily degrades conditioning.

\begin{table}[h!]
    \centering
    \begin{tabular}{lc}
    \toprule
    \textbf{Hyperparameter} & \textbf{Value} \\
    \midrule
        Epochs & $5$ \\
        Batch size & $256$ \\
        Gradient accumulation steps & $5$ \\
        Learning rate & $10^{-5}$ \\
        Maximum number of groups & $250$ \\
        Hidden dimension & $192$ \\
        Sequence layers & $8$ \\
        Sequence heads & $12$ \\
        Set layers & $16$ \\
        Set heads & $24$ \\
        Quantile levels $Q$ & $\{0.25, 0.5, 0.75\}$ \\
        $\lambda_{\text{agg}}$ & $0.1$ \\
        $\lambda_{\text{entity}}$ & $0.2$ \\
        Parameter count & $10.9$M \\
        \bottomrule
    \end{tabular}
    \caption{The hyperparameters used for the HAT-GPT-S model.}
    \label{tab:hatgpts-hyperparams}
\end{table}

\subsection{Baselines and Comparison Protocol}
\label{apx:baselines}

\looseness=-1 We compare against three baselines on supported tasks and the same evaluation dataset (\Cref{sec: exp-eval}) unless noted: XGBoost \cite{tianqi2016xgboost} (the industry-standard tabular model), TabDPT \cite{ma2025tabdpt} (a tabular foundation model), and KumoRFM-2 \cite{hudovernik2026kumorfm} (a relational foundation model over linked tables, which captures cross-relationships and temporal information). Evaluation spans five tasks in two regimes. All models (XGBoost, TabDPT, KumoRFM-2, and HAT-GPT-S) see the same grouped, aggregated data and the same next-month per-group amount target, TabDPT and KumoRFM-2 in-context without fine-tuning and the others by training, differing in architecture and input representation but not in the target. KumoRFM-2 receives the same data as linked tables (prediction rows, entities, merchants, and groups with their monthly amounts) and predicts from about 20{,}000 randomly drawn training examples, the largest context that fit our time and memory limits, with two-hop sampling, which reaches the other groups of the same entity and other entities' groups at the same merchant, and performed best on every task. \emph{Direct-inference} tasks (cashflow forecasting, spending-activity prediction, and trend detection) are read from each model's grouped predictions with no task-specific head; we use ``zero-shot'' in the forecasting-foundation-model sense, the pretrained model applied to held-out entities and months with no fine-tuning, rather than to imply the baselines are untrained (cashflow coincides with the pretraining objective, whereas activity and trend are unseen tasks derived from the same predictions by a fixed rule). \emph{Representational} tasks (churn and fraud) instead probe the learned embeddings: the model that emits embeddings (HAT-GPT-S) feeds a downstream XGBoost classifier (for churn, Stage-1 group embeddings are first aggregated to the entity level by centroid averaging), while XGBoost, TabDPT, and KumoRFM-2 use handcrafted features (FE) or raw data directly; all are scored by ROC-AUC and PR-AUC. The tasks deliberately vary in objective and granularity: cashflow is closest to the pretraining objective, churn probes long-horizon inactivity, and fraud tests whether aggregate-level representations transfer to transaction-level risk.

\looseness=-1 We omit flat, event-level payment foundation models from the
direct-inference comparison. TransactionGPT~\cite{dou2025transactiongpt} and
PRAGMA~\cite{ostroukhov2026pragma} are not publicly released;
TabFormer~\cite{padhi2021tabular} is, but it predicts the next event and would
need a recursive rollout, or a bolted-on supervised head, to produce the
monthly per-group aggregate target, so a comparison would measure the rollout
as much as the model.

\subsection{Downstream Task Definitions}
\label{app:task-definitions}

Each task below states what is predicted and at which hierarchy. The
corresponding metrics are defined in \Cref{apx:metrics}; churn and fraud
label and feature definitions are in \Cref{apx:churn} and \Cref{apx:fraud}.

\paragraph{Cashflow forecasting.}\label{subsub:d_t__cashflow_pred}

We test predicted future spend at two hierarchies: group level (individual group spend, equivalent to the pretraining objective) and entity level (the sum of group predictions against the aggregate ground truth; additivity holds by construction for every model, so this measures whether the summed predictions are accurate as a whole). Performance is measured by symmetric Mean Absolute Percentage Error (sMAPE), which accommodates the several orders of magnitude spanned by spend and penalizes over- and under-prediction symmetrically (\Cref{apx:metrics}). Per-category spend accuracy is reported in \Cref{app:per-task-results}.

\paragraph{Spending activity prediction.}\label{subsub:d_t__spending_activity}

This task evaluates how accurately the model identifies \emph{where} future spending occurs, \ie the set of active spending groups of an account, irrespective of the exact amounts. A group is considered \emph{active} when its amount is strictly positive. As in cashflow, the task is assessed at group and entity level, where the entity-level value is the number of groups predicted active.

At the entity-level, we report the Mean Absolute Error (MAE) between the number of predicted active groups and the number of ground-truth active groups. At the group-level, activity prediction reduces to a binary decision, whether a given group is active. We therefore treat each group--month as a binary label with the active class as positive and report the F1-score, computed globally over all group--months.

\paragraph{Trend detection.}\label{subsub:d_t__trend_detection}

This task evaluates whether the model can predict the correct \emph{direction} of spending change relative to recent behaviour, formulated as a three-class classification problem (spending decrease, no change, or spending increase). The same two hierarchies (\ie group- and entity-level) are used as in the two previous tasks.

The labeling rule, a scale-robust relative change with a $5\%$ flat threshold,
and the macro-averaged F1 metric are defined in \Cref{apx:metrics}.

\paragraph{Churn prediction.}\label{subsec:churn_labeling}

We analyse whether the model learns whether a given entity will cease transactional activity in the near future, known as \textit{churn}. Churn is defined with respect to a predefined target period (\ie the evaluation dataset target months) and a subsequent monitoring horizon. In line with industry practice, we use a monitoring horizon of three months.

With target period $P_0$, the immediately preceding period $P_{-1}$, and a
three-month monitoring horizon $P_1,\ldots,P_H$ ($H=3$), the \textit{primary}
definition labels an entity as churned if it is active in $P_0$ but has no
transactions in any of $P_1,\ldots,P_H$ (entities already inactive in $P_0$ are
treated as non-churn, their cessation predating the target). A \textit{relaxed}
definition drops the $P_0$-activity requirement and instead starts the horizon at
$P_0$, corresponding to a reactivation rather than proactive-retention setting and
making churn easier to learn. Both are evaluated (\Cref{sec: exp-eval}); the formal
label definitions are given in \Cref{apx:churn-def}.

Unlike the other tasks, churn uses an entity-level split of the evaluation set: 70\% for training, 10\% for validation, and 20\% for testing. No entity appears in more than one split, and the modeling population is restricted to entities active in $P_{-1}$. The handcrafted features (for the baselines) and the churn labels are derived from the ungrouped per-transaction history (\Cref{sec: exp-eval}); the exact feature set is proprietary and is not disclosed. The positive-class rate is $\approx 2.4\%$ (primary) and $3.4\%$ (relaxed).

\paragraph{Fraud detection.}

Fraud detection is a transaction-level binary task, unlike the entity- and group-level tasks above: it tests whether the aggregate-level representations remain useful on non-grouped data. Handcrafted features combine raw transaction attributes with windowed group- and entity-level aggregates; we also evaluate raw fields alone as a baseline. Embeddings are extracted from the grouped data for the 12 prior calendar months (e.g.\ a March-2025 transaction uses embeddings from February 2024--February 2025 inputs), with training on 2024 and evaluation on the first three months of 2025; pretraining months and accounts are disjoint from this window. The exact feature set is proprietary and is not disclosed. Fraud is extremely imbalanced ($0.04\%$ positive), so non-fraud transactions are downsampled $20\times$, giving a training positive rate of about $0.7\%$.

\subsection{Evaluation Metrics}
\label{apx:metrics}

\paragraph{sMAPE (cashflow forecasting).}
Let $\{(y_i,\hat{y}_i)\}_{i=1}^{n}$ denote the true and estimated values. The
symmetric Mean Absolute Percentage Error is
\begin{equation}
    \frac{2}{n}\sum_{i=1}^{n}\frac{|y_i-\hat{y}_i|}{|y_i|+|\hat{y}_i|}.
\end{equation}

\paragraph{Why sMAPE.}
Three properties of transaction amounts constrain the choice of metric. Spend
spans several orders of magnitude, so absolute errors such as MAE or RMSE are
dominated by the largest accounts. Many group-month targets are zero or near
zero, so MAPE is undefined or explodes. Of the three, sMAPE is the only one that
is both scale-free and bounded, with each term at most 2, and its symmetry avoids
rewarding systematic under-prediction. Boundedness carries a cost: any nonzero
prediction on a zero target scores the maximum, however small it is. To keep that
from penalising models that predict small positive amounts for inactive groups,
all predictions below \$0.50 are set to \$0 for every model before scoring. The
term for a zero prediction on a zero target, formally $0/0$, is defined as zero
error. Group-level sMAPE is computed over
all group-months, active and inactive, so it rewards predicting inactivity
correctly as well as predicting amounts; the per-category results in
\Cref{tab:cashflow_mcgs_ver} exclude sporadic groups and are therefore not
comparable to the overall figure.

\paragraph{Objectives and outliers.}
All models are trained on log-transformed amounts, so the dynamic range is
handled for every one of them. What differs is robustness to the heavy tail that
remains in log space. The pinball loss penalises absolute rather than squared
deviations, so extreme residuals do not dominate it, and it allows the model to
place mass at exactly zero for inactive groups. The entity head uses a Huber loss
for the same reason, since entity totals contain large outliers. The baselines differ in this respect. KumoRFM-2 is pretrained with a quantile loss, so it shares the robustness of our group loss. XGBoost and TabDPT are trained with standard configurations.

\paragraph{Trend detection.}
For each hierarchy we take the month-over-month change $\Delta_y$ between the
target-month amount (predicted or observed) and the prior month's amount, then normalize it by $s_y = \max(|y_{\text{prev}}|,\epsilon)$
($\epsilon = 10^{-6}$) for scale-robustness, giving the relative change
$r_y = \Delta_y/s_y$. With a flat threshold $\tau = 0.05$, each unit is labeled
\[
c_i =
\begin{cases}
\text{decrease}, & r_i < -\tau, \\
\text{flat}, & |r_i| \leq \tau, \\
\text{increase}, & r_i > \tau,
\end{cases}
\]
and performance is the macro-averaged F1 over the three classes, which matters
because the class distribution is strongly hierarchy-dependent: the flat class
dominates at the group level, largely an artefact of sparsity (many groups have
zero spending in both the target and preceding month), but not at the entity
level, where aggregation makes zero-spending cases far less frequent.

\subsection{Churn}
\label{apx:churn}

\subsubsection{Label definitions.}
\label{apx:churn-def}

Let $P_0$ be the target period, $P_{-1}$ the period immediately preceding it, and
$P_1,\ldots,P_H$ ($H=3$) the monitoring horizon. For entity $c$, the activity
indicator in period $P_j$ is
\[
A_c(P_j) =
\begin{cases}
1, & \text{if entity } c \text{ has at least one transaction in } P_j, \\
0, & \text{otherwise}.
\end{cases}
\]
The \textit{primary} churn label is
\[
y_c =
\begin{cases}
1, & \text{if } A_c(P_0) = 1 \text{ and } \sum_{h=1}^{H} A_c(P_h) = 0, \\
0, & \text{otherwise},
\end{cases}
\]
so an entity is churned only if it is active in the target period $P_0$ and
inactive throughout $P_1,\ldots,P_H$; entities with no transaction in $P_0$ are
assigned to the non-churn class, their cessation assumed to predate $P_0$.

We also consider a \textit{relaxed} definition. It uses the same eligibility
criterion (entities must be active in the period $P_{-1}$ immediately preceding
the target period) but does not require a transaction in the target period;
instead the monitoring horizon starts at the beginning of $P_0$. The relaxed label is
\[
\tilde{y}_c =
\begin{cases}
1, & \text{if } \sum_{h=0}^{H-1} A_c(P_h) = 0, \\
0, & \text{otherwise},
\end{cases}
\]
so for $H=3$ an entity is churned if it is active in $P_{-1}$ but has no
transactions in $P_0$, $P_1$, $P_2$. Compared with the primary definition, this
captures cessation at the $P_{-1}$/$P_0$ boundary rather than requiring the last
transaction to fall within the target period. The two definitions map to
different use cases: the primary definition supports proactive retention (labels
only entities that remain active into $P_0$ and then go inactive), while the
relaxed definition corresponds to a reactivation setting (it includes entities
whose inactivity begins before $P_0$); over a sufficiently short horizon, absence
of activity need not imply provider switching, so reactivation may still be
feasible. The relaxed definition also makes churn patterns easier to learn while
remaining aligned with real-world use.

\subsubsection{Downstream classifier hyperparameters.}

\Cref{tab:xgb_hyperparams} lists the XGBoost configuration used for churn.

\begin{table}[h!]
\centering
\begin{tabular}{lc}
\toprule
\textbf{Hyperparameter} & \textbf{Value} \\
\midrule
Number of estimators    & 1000  \\
Maximum depth           & 6     \\
Minimum child weight    & 7     \\
Subsample ratio         & 0.6   \\
Column subsample ratio  & 0.6   \\
Learning rate           & 0.02  \\
Early stopping rounds   & 20    \\
\bottomrule
\end{tabular}
\caption{Hyperparameter configuration of XGBoost models used in churn prediction experiments.}
\label{tab:xgb_hyperparams}
\end{table}

\subsection{Fraud: Downstream Classifier Hyperparameters}
\label{apx:fraud}

\Cref{tab:xgb_hyperparams_fraud} lists the XGBoost configuration used for fraud.

\begin{table}[h!]
\centering
\begin{tabular}{lc}
\toprule
\textbf{Hyperparameter} & \textbf{Value} \\
\midrule
Number of estimators    & 500  \\
Maximum depth           & 6     \\
Minimum child weight    & 1     \\
Subsample ratio         & 0.8   \\
Column subsample ratio  & 0.8   \\
Learning rate           & 0.1  \\
Early stopping rounds   & 50    \\
\bottomrule
\end{tabular}
\caption{Hyperparameter configuration of XGBoost models used in fraud detection experiments.}
\label{tab:xgb_hyperparams_fraud}
\end{table}

\section{Per-Task Results}
\label{app:per-task-results}

This appendix reports the full per-task results summarized in
Table~\ref{summary-table}, including breakdowns not shown in the main text:
per-category cashflow accuracy, both churn definitions (primary and relaxed),
and all fraud input configurations.

\looseness=-1 For direct inference HAT-GPT-S improves on the baselines, narrowly at the group level and by wide margins at the entity level: group-level cashflow sMAPE falls from 0.76 (XGBoost) to 0.25, spending-activity group F1 rises from 0.49 to 0.72, and trend-detection entity macro-F1 from 0.38 to 0.68. For representational inference the gains are smaller: here the embeddings alone are compared head-to-head against strong handcrafted features supplied to the same fixed classifier, so the comparison measures whether the learned representation can substitute for manual feature engineering rather than raw predictive power. On both churn and fraud the HAT-GPT-S embeddings match or beat the handcrafted-feature baseline supplied to the same classifier, and, as the per-task tables show, adding the handcrafted features on top of the embeddings gives only a small further gain.

\subsection{Cashflow Prediction}\label{ssec: cashflow results}

\Cref{tab:cashflow_whole_dataset} showcases the effect of the entity-focused model components and training. Adding the cross-group module (Stage 2) slightly worsens the model's performance at predicting the spend of individual groups, but greatly improves its accuracy at the entity level, broadening its usability.

\begin{table*}[ht]
\centering
\begin{tabular}{l cc cc }
\toprule
\multirow{2}{*}{Model} & \multicolumn{2}{c}{Group} & \multicolumn{2}{c}{Entity} \\
\cmidrule(lr){2-3} \cmidrule(lr){4-5}
 & sMAPE$\,\downarrow$ & \% chg. & sMAPE$\,\downarrow$ & \% chg. \\
\midrule
XGBoost  & 0.7589           & ---        & 1.2974          & ---        \\
TabDPT   & 0.5683	        & $-25.12\%$ & 1.0419          & $-19.69\%$ \\
KumoRFM-2 & 0.2683          & $-64.65\%$ & 0.9666          & $-25.50\%$ \\
HAT-GPT-S (Stage 1) & \textbf{0.2391}  & $-68.49\%$ & 0.7435          & $-42.69\%$ \\
HAT-GPT-S & 0.2491           & $-67.18\%$ & \textbf{0.4591} & $-64.61\%$ \\
\bottomrule
\end{tabular}
\caption{Spend estimation for individual groups and aggregated to entity, \% change as compared to XGBoost model performance. Arrows next to metrics indicate whether lower ($\downarrow$) or higher ($\uparrow$) values are better; best value per metric in bold.}
\label{tab:cashflow_whole_dataset}
\end{table*}

In \Cref{tab:cashflow_mcgs_ver} we show the models' performance on specific merchant categories, restricting the analysis to non-sporadic groups (we exclude groups without at least one transaction in each of the last three months). The values are higher than the overall figure in \Cref{tab:cashflow_whole_dataset}, as expected: restricting to non-sporadic groups removes the inactive group-months, which score 0 when correctly predicted as zero and so lower the overall figure (\Cref{apx:metrics}). The per-category values are not comparable to it.

We additionally observe that models perform better on the regular-spend categories compared to the more irregular ones, like gambling.

\begin{table*}[ht]
\centering
\small\setlength{\tabcolsep}{4pt}
\begin{tabular}{l cc cc cc cc}
\toprule
\multirow{2}{*}{Model} & \multicolumn{2}{c}{Gambling} & \multicolumn{2}{c}{Cash services} & \multicolumn{2}{c}{Sports and Recreation} & \multicolumn{2}{c}{Telecom utilities}\\
\cmidrule(lr){2-3} \cmidrule(lr){4-5} \cmidrule(lr){6-7} \cmidrule(lr){8-9}
 & sMAPE$\,\downarrow$ & vs.\ Gambling & sMAPE$\,\downarrow$ & vs.\ Gambling & sMAPE$\,\downarrow$ & vs.\ Gambling & sMAPE$\,\downarrow$ & vs.\ Gambling \\
\midrule
XGBoost  & 1.2050 & --- & 1.1897 & $-1.27 \%$  & 0.8712 & $-27.70 \%$ & 0.7069 & $-41.34 \%$ \\
TabDPT   & 1.2455 & --- & 1.2555 & $+0.80 \%$  & 0.8050 & $-35.37 \%$ & 0.7029 & $-43.56 \%$ \\
KumoRFM-2 & 1.1999 & --- & 1.1974 & $-0.21 \%$ & 0.8543 & $-28.80 \%$ & 0.6411 & $-46.57 \%$ \\
HAT-GPT-S (Stage 1) & \textbf{0.9910} & --- & \textbf{0.9094} & $-8.23 \%$  & \textbf{0.5004} & $-49.51 \%$ & \textbf{0.4196} & $-57.66 \%$ \\
HAT-GPT-S   & 1.0525 & --- & 0.9224 & $-12.36 \%$ & 0.5820 & $-44.71 \%$ & 0.4919 & $-53.27 \%$ \\
\bottomrule
\end{tabular}
\caption{Per-category sMAPE for non-sporadic groups. ``vs.\ Gambling'' is each model's change relative to its own error on Gambling, the most irregular category: a larger drop means the model gains more from regularity. Best value per category in bold.}
\label{tab:cashflow_mcgs_ver}
\end{table*}

\subsection{Spending Activity Prediction}
\label{subsec:spending_activity}

\Cref{tab:spending_activity} reports the spending-activity results; the task and its entity-level (MAE) and group-level (F1) metrics are defined in \Cref{subsub:d_t__spending_activity}. We again observe the best performance from the entity based hierarchical transformer model.

\begin{table*}[ht]
\centering
\begin{tabular}{l cc cc }
\toprule
\multirow{2}{*}{Model} & \multicolumn{2}{c}{Group} & \multicolumn{2}{c}{Entity} \\
\cmidrule(lr){2-3} \cmidrule(lr){4-5}
 & F1$\,\uparrow$ & \% chg. & MAE$\,\downarrow$ & \% chg. \\
\midrule
XGBoost  & 0.4939 & ---        & 22.7197 & ---        \\
TabDPT   & 0.5499 & $11.34\%$  & 14.5737 & $-35.85\%$ \\
KumoRFM-2 & 0.6911 & $39.93\%$ & 3.8362  & $-83.12\%$ \\
HAT-GPT-S (Stage 1) & 0.6871 & $39.12\%$ & 5.1444 & $-77.36\%$ \\
HAT-GPT-S   & \textbf{0.7190} & $45.58\%$ & \textbf{2.8402} & $-87.50\%$ \\
\bottomrule
\end{tabular}
\caption{Spending Activity results, \% change as compared to XGBoost model performance. Best value per metric in bold.}
\label{tab:spending_activity}
\end{table*}

\subsection{Trend Detection}
\label{subsec:trend_detection}

\Cref{tab:trend_detection} reports the trend-detection results; the task and its macro-averaged F1 metric are defined in \Cref{subsub:d_t__trend_detection}. The hierarchical model outperforms all baselines at both the group and the entity level.

\begin{table*}[ht]
\centering
\begin{tabular}{l cc cc }
\toprule
\multirow{2}{*}{Model} & \multicolumn{2}{c}{Group} & \multicolumn{2}{c}{Entity} \\
\cmidrule(lr){2-3} \cmidrule(lr){4-5}
 & macro F1$\,\uparrow$ & \% chg. & macro F1$\,\uparrow$ & \% chg. \\
\midrule
XGBoost  & 0.6633 & ---        & 0.3781 & ---        \\
TabDPT   & 0.6977 & $5.19\%$ & 0.4726 & $24.99\%$  \\
KumoRFM-2 & 0.7644 & $15.24\%$ & 0.5249 & $38.83\%$ \\
HAT-GPT-S (Stage 1) & 0.7538 & $13.64\%$ & 0.5166 & $36.63\%$ \\
HAT-GPT-S      & \textbf{0.7785} & $17.37\%$ & \textbf{0.6785} & $79.45\%$ \\
\bottomrule
\end{tabular}
\caption{Trend detection results, \% change as compared to XGBoost model performance. Arrows next to metrics indicate whether lower ($\downarrow$) or higher ($\uparrow$) values are better; best value per metric in bold.}
\label{tab:trend_detection}
\end{table*}

\subsection{Churn Prediction}

\Cref{tab:churn_auc_results} shows that the full model's embeddings outperform the baseline XGBoost model trained on handcrafted features under both churn definitions; the Stage~1 embeddings do so under the primary definition but fall short on PR-AUC under the relaxed one. The full model's representation therefore substitutes for the hand-crafted features, and the Stage~1 representation only partly. However, the model that combined embeddings with handcrafted features achieved a small improvement over the embedding-only models, suggesting that the handcrafted features may contain some complementary information not captured by the embeddings. All XGBoost models use the same hyperparameters detailed in \cref{tab:xgb_hyperparams}.

\begin{table*}[ht]
\centering
\begin{tabular}{l l c c c c}
\toprule
\multirow{2}{*}{Definition} & \multirow{2}{*}{Model}
  & \multicolumn{2}{c}{ROC-AUC $\uparrow$} & \multicolumn{2}{c}{PR-AUC $\uparrow$} \\
\cmidrule(lr){3-4} \cmidrule(lr){5-6}
 & & Value & \% incr. & Value & \% incr. \\
\midrule
\multirow{7}{*}{Primary}
        & XGBoost FE                              & 0.8176 & ---     & 0.0921 & ---      \\
        & TabDPT FE                               & 0.7947 & -2.80\% & 0.0795 & -13.64\% \\
        & KumoRFM-2 FE                            &0.8452 & +3.38\% & 0.1008 & +9.45\%  \\
        & HAT-GPT-S (Stage 1) Emb.                & 0.8365 & +2.31\% & 0.0963 & +4.59\%  \\
        & HAT-GPT-S (Stage 1) Emb. + FE           & 0.8547 & +4.55\% & 0.1097 & +19.13\% \\
        & HAT-GPT-S Emb.                          & 0.8630 & +5.56\% & 0.1303 & +41.50\% \\
        & HAT-GPT-S Emb. + FE                     & \textbf{0.8692} & +6.31\% & \textbf{0.1363} & +48.02\% \\
\midrule
\multirow{7}{*}{Relaxed}
        & XGBoost FE                              & 0.9483 & ---     & 0.4056 & ---      \\
        & TabDPT FE                               & 0.9427 & -0.59\% & 0.3754 & -7.44\%  \\
        & KumoRFM-2 FE                            &0.9625 & +1.50\% & 0.4374 & +7.84\%  \\
        & HAT-GPT-S (Stage 1) Emb.                & 0.9522 & +0.41\% & 0.3798 & -6.35\%  \\
        & HAT-GPT-S (Stage 1) Emb. + FE           & 0.9663 & +1.89\% & 0.4732 & +16.67\% \\
        & HAT-GPT-S Emb.                          & 0.9643 & +1.69\% & 0.4619 & +13.90\% \\
        & HAT-GPT-S Emb. + FE                     & \textbf{0.9703} & +2.32\% & \textbf{0.5015} & +23.65\% \\
\bottomrule
\end{tabular}
\caption{Churn prediction models performance. Arrows next to metrics indicate whether lower ($\downarrow$) or higher ($\uparrow$) values are better; best value per metric and label definition in bold.}
\label{tab:churn_auc_results}
\end{table*}

The improvement from adding handcrafted features on top of embeddings was limited, indicating that the additional effort required for manual feature engineering may not be justified in practical applications. In such cases, using embeddings alone may offer a more efficient and scalable solution. Moreover, embeddings can be reused across different downstream tasks, further increasing their practical value and cost efficiency.

\subsection{Fraud Detection}

We compare nine input configurations for fraud classification (\Cref{tab:fraud_auc_results}). Besides the raw transaction fields and the hand-engineered baseline features, we consider embeddings from the HAT-GPT-S (Stage 1), HAT-GPT-S (Stage 1+2), and HAT-GPT-S (Stage 1+2+entity) models (\Cref{sec: exp-eval}; the last is the full model of \Cref{summary-table}), using in each case the full set of representations the model produces. All embedding-based configurations use XGBoost as the downstream classifier, sharing a common hyperparameter configuration, detailed in \Cref{tab:xgb_hyperparams_fraud}. We also evaluate TabDPT as an alternative classifier. All configurations include the raw transaction fields.

\begin{table*}[ht]
\centering
\small\setlength{\tabcolsep}{3pt}
\begin{tabular}{@{}l ccccc cc cc@{}}
\toprule
\multirow{2}{*}{Model} & \multicolumn{5}{c}{Inputs} & \multicolumn{2}{c}{ROC-AUC $\uparrow$} & \multicolumn{2}{c}{PR-AUC $\uparrow$} \\
\cmidrule(lr){2-6} \cmidrule(lr){7-8} \cmidrule(lr){9-10}
 & Raw & FE & Emb$_\text{1}$ & Emb$_\text{1+2}$ & Emb$_\text{e}$ & Value & \% chg. & Value & \% chg. \\
\midrule
Raw fields & \checkmark &  &  &  &  & 0.8296 & $-6.03\%$ & 0.0038 & $-58.00\%$ \\
XGBoost FE & \checkmark & \checkmark &  &  &  & 0.8828 & --- & 0.0091 & --- \\
TabDPT FE & \checkmark & \checkmark &  &  &  & 0.7898 & $-10.54\%$ & 0.0021 & $-76.39\%$ \\
KumoRFM-2 & \checkmark &  &  &  &  & 0.8655 & $-1.96\%$ & 0.0051 & $-43.96\%$ \\
HAT-GPT-S (Stage 1) Emb. & \checkmark &  & \checkmark &  &  & 0.8372 & $-5.17\%$ & 0.0043 & $-52.45\%$ \\
HAT-GPT-S (Stage 1+2) Emb. & \checkmark &  &  & \checkmark &  & 0.8809 & $-0.22\%$ & 0.0085 & $-6.68\%$ \\
HAT-GPT-S (Stage 1+2+entity) Emb. & \checkmark &  &  &  & \checkmark & 0.8971 & $+1.62\%$ & 0.0219 & $+140.84\%$ \\
HAT-GPT-S (Stage 1+2) Emb. + FE & \checkmark & \checkmark &  & \checkmark &  & 0.8916 & $+0.99\%$ & 0.0114 & $+25.40\%$ \\
HAT-GPT-S (Stage 1+2+entity) Emb. + FE & \checkmark & \checkmark &  &  & \checkmark & \textbf{0.9036} & $+2.35\%$ & \textbf{0.0238} & $+162.39\%$ \\
\bottomrule
\end{tabular}
\caption{Fraud detection models performance. The left-hand columns indicate which input groups each configuration uses: Raw transaction fields, hand-engineered (FE) baseline features, HAT-GPT-S (Stage 1) embeddings (Emb$_\text{1}$), HAT-GPT-S (Stage 1+2) embeddings (Emb$_\text{1+2}$), and HAT-GPT-S (Stage 1+2+entity) embeddings (Emb$_\text{e}$). Relative change (\% chg.) is computed with respect to the hand-engineered feature baseline (XGBoost FE); best value per metric in bold. Arrows next to metrics indicate whether lower ($\downarrow$) or higher ($\uparrow$) values are better.}
\label{tab:fraud_auc_results}
\end{table*}

The HAT-GPT-S (Stage 1+2+entity) model embeddings yield the strongest single-input configuration, and combining them with the hand-engineered features gives the best overall results on both metrics. Fraud performance rises with each added component (ROC-AUC 0.8372 for Stage~1, 0.8809 for Stage~1+2, 0.8971 for the full model); the full model's embeddings beat the handcrafted feature baseline. The relative changes are markedly larger for PR-AUC than for ROC-AUC; this reflects the extreme class imbalance of the task, under which absolute PR-AUC values are small and therefore sensitive in relative terms.

\end{document}